\documentclass{l4dc2027}

\usepackage{times}

\makeatletter
\g@addto@macro\normalsize{%
  \setlength\abovedisplayskip{5pt plus 2pt minus 2pt}%
  \setlength\belowdisplayskip{5pt plus 2pt minus 2pt}%
  \setlength\abovedisplayshortskip{2pt plus 2pt}%
  \setlength\belowdisplayshortskip{4pt plus 2pt minus 2pt}%
}
\makeatother

\newcounter{claimquote}
\newenvironment{numquote}
  {\refstepcounter{claimquote}\begin{quote}\textbf{(Q\theclaimquote)}~}
  {\end{quote}}

\usepackage{booktabs}
\graphicspath{{figures/}{figures/tikz/}}   
\usepackage{multirow}
\usepackage[font=small]{caption}
\usepackage{tikz}
\usetikzlibrary{positioning,arrows.meta,fit,calc,backgrounds}
\definecolor{kfmline}{HTML}{1F5F7A}
\definecolor{kfmblue}{HTML}{D6ECF8}
\definecolor{kfmgreen}{HTML}{DDF0D3}
\definecolor{kfmgreendark}{RGB}{30,110,40}
\definecolor{kfmorange}{HTML}{E06A2C}   
\newcommand{\kdiff}[1]{\textcolor{kfmorange}{#1}}
\newcommand{\revision}[1]{\textcolor{black}{#1}}
\usepackage{comment}
\makeatletter
\long\def\@makecaption#1#2{%
   \vskip 10pt
   \setbox\@tempboxa\hbox{#1: #2}%
   \ifdim \wd\@tempboxa >\hsize
       {\noindent \small #1: #2\par}%
   \else
       \hbox to\hsize{\hfil\box\@tempboxa\hfil}%
   \fi}
\makeatother

\newcommand{\R}{\mathbb{R}}
\newcommand{\C}{\mathbb{C}}
\newcommand{\E}{\mathbb{E}}

\newcommand{\Lc}{\mathcal{L}}
\newcommand{\Uc}{\mathcal{U}}
\newcommand{\cW}{\mathcal{W}}
\newcommand{\cM}{\mathcal{M}}
\newcommand{\cL}{\mathcal{L}}
\newcommand{\cX}{\mathcal{X}}
\newcommand{\cF}{\mathcal{F}}

\newcommand{\sg}{\operatorname{sg}}
\newcommand{\kLSD}{\texorpdfstring{$k$}{k}-LSD}

\newcommand{\kPSD}{\texorpdfstring{$k$}{k}-PSD}
\newcommand{\kiMF}{\texorpdfstring{$k$}{k}-iMF}

\usepackage{enumitem}
\makeatletter
\newcommand{\marginnote@right}[2]{%
  \begingroup
  \@mparswitchfalse
  \normalmarginpar
  \marginpar{%
    \raggedright\sloppy
    \color{#1}\tiny\ttfamily\hyphenchar\font=`\-\relax #2%
  }%
  \endgroup
}
\newcommand{\marginJC}[1]{\marginnote@right{red}{JC: #1}}
\newcommand{\marginDS}[1]{\marginnote@right{blue}{DS: #1}}
\newcommand{\marginCC}[1]{\marginnote@right{purple}{CC: #1}}
\makeatletter
\renewcommand*{\@jmlrenddoc}{%
  \FloatBarrier
  \ifdim\pagegoal=\maxdimen
    \immediate\write\@auxout{\string\newlabel{jmlrend}{{}{\number\numexpr\value{page}-1\relax}{}{}{}}}%
  \else
    \phantomsection
    \protected@edef\@currentlabelname{end of \@shorttitle}%
    \label{jmlrend}\null
  \fi
  \global\let\@reprint\@empty
}
\makeatother

\makeatother

\title[Koopman Flow Maps]{Koopman Flow Maps: Mode Structure for
Flow Map Matching}

\coltauthor{\Name{Dhruv Shah} \Email{dshah@ucsd.edu}\\
  \Name{Jorge Cort{\'e}s} \Email{cortes@ucsd.edu}\\
  \addr Contextual Robotics Institute and Department of Mechanical and
  Aerospace Engineering, UC San Diego}

\begin{document}
\maketitle

\begin{abstract}
  We exploit the connection between dynamical systems and few-step
  generative models to introduce Koopman Flow Maps (KFMs), a
  structured parametrization for flow map matching obtained from a
  Koopman mode decomposition. KFMs can be trained from scratch and
  possess several structural advantages. We characterize the class of
  flow maps that can be represented exactly using a Koopman
  representation. We show that the standard (Lagrangian, Eulerian,
  Progressive) loss functions used to train unstructured flow maps all
  arise from the same self-consistency metric when written through the
  KFM parametrization. This self-consistency metric closely mirrors
  the invariance-based objectives minimized in data-driven Koopman
  approximations of dynamical systems. Empirically, with matched
  training budgets and backbone architectures, KFMs outperform their
  unstructured counterparts on image generation, suggesting that the
  Koopman structure provides a better inductive bias for building
  few-step generative models. Finally, as in the Koopman analysis of
  fluid flows, the learned modes and eigenvalues of a KFM decompose a
  few-step generative model into interpretable components.
\end{abstract}


\section{Introduction}
\label{sec:intro}

Generative models learn to sample from an unknown probability
distribution using only samples drawn from it
\citep{IG-etal:14,DPK-MW:14,JH-AJ-PA:20,YS-etal:21}. They are central
to modern machine learning, with widespread applications in image
generation \citep{RR-AB-DL-PE-BO:22,PE-etal:24}, robot imitation
learning \citep{CC-etal:23,KB-etal:24}, world models
\citep{EA-etal:24,JB-etal:24}, optimal control
\citep{MJ-YD-JBT-SL:22}, motion planning \citep{JC-AL-MB-DK-JP:23},
and more. {Flow matching} and its variants \citep{YL-etal:24},
rooted in dynamical systems theory, have emerged as a popular approach
to building generative models.  These methods learn a time-dependent vector
field $u_t(x)$ and generate new samples by drawing $x_0$ from a known
distribution (typically standard Gaussian) and integrating the
ordinary differential equation (ODE) $\dot x_t = u_t(x_t)$ from $t=0$
to $t=1$, so that $x_1$ approximately follows the desired data
distribution.  Each integration step requires a Network Function
Evaluation (NFE) of a large neural network, making sampling expensive.

In order to improve inference time, {flow map matching}
algorithms \citep{NB-MA-EVE:24,NB-MA-EVE:25,ZG-MD-XB-JK-KH:25} learn
the flow map of the ODE directly. The two-time flow map $X_{s,t}$ is a
well known object in the dynamical systems literature \citep{PH-02}:
$X_{s,t}$ evaluated at the state $x_s$, at start time $s$, outputs the
state $x_t$ at end time $t$ along the same solution. Thus, a new
sample can be produced with as few as one NFE: $x_1 = X_{0,1}(x_0)$.
While the flow map of a linear time-varying system is given by its
state-transition matrix, no such closed-form expression exists for
general nonlinear time-varying systems. For generative models, flow
maps are trained either by distillation or by
self-distillation. Distillation involves first learning a
flow-matching model and using that to build a flow
map. Self-distillation enforces the consistency of the flow map (e.g.,
the composition property) along trajectories without a pretrained
model and enables training from scratch. \citet{NB-MA-EVE:25} unify
self-distillation through the Lagrangian, Eulerian and Progressive
self-distillation objectives (LSD, ESD and PSD).  To parametrize the
flow map $X_{s,t}(x)$, all of these methods use an unstructured
network, typically a diffusion transformer (DiT) \citep{WP-SX:23}
conditioned on the initial~$s$ and final~$t$ times.

\begin{figure}[t]
\centering
\includegraphics{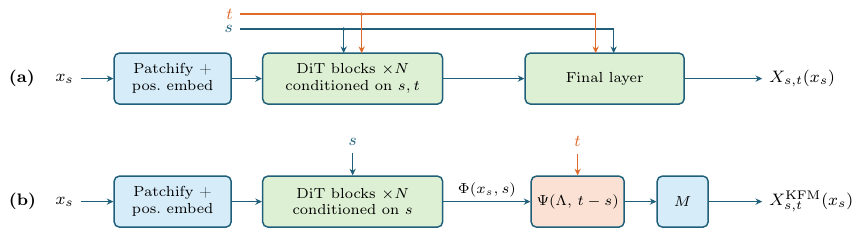}
\caption{\textbf{(a)} An unstructured flow map conditions every block
  of a diffusion transformer (DiT) on both the start time $s$ and the
  end time $t$. \textbf{(b)} A KFM conditions the DiT on $s$ only. The
  end time $t$ enters only through the closed-form
  $\Psi(\Lambda,t-s)$, and the matrix $M$ acts as the final layer.}
\label{fig:architecture}
\end{figure}

Koopman operator theory \citep{AM-YS-IM:20} offers an alternative,
principled perspective rooted in dynamical systems theory for learning
flow maps. The Koopman operator associated with a nonlinear dynamical
system acts linearly on functions of the state, called
observables. The operator has become popular in dynamics and control
because of its linear structure, which can be exploited for the
analysis and control of nonlinear systems, along with its amenability
to data-driven approximation. A finite-dimensional Koopman
representation evolves a set of observables (latent variables)
linearly and this evolution is known in closed form via the state
transition matrix of the latent dynamics. If the state velocity can be
reconstructed from the observables, then learning such a
representation provides the flow map of the ODE.  Importantly, the
linearity of the Koopman operator imposes additional structure on the
learned flow map, whereas existing flow map matching algorithms
parametrize the flow map without any such structure. Such structure
could be exploited for interpretability, model fine-tuning, speeding
up computations at inference time. This motivates the question:
\vspace{-0.2cm}
\begin{numquote}\label{q:flowmap}
  \emph{Can Koopman structure in flow map matching yield interpretable models while matching or improving the sample quality of unstructured approaches?}  
\end{numquote}
%
%
\vspace{-0.2cm}
To answer this question, we introduce {Koopman Flow Maps} (KFMs),
a parametrization of the flow map derived from a Koopman mode
decomposition for the time-extended dynamics, in which time is
appended to the state so that the ODE becomes autonomous. Unlike an
unstructured flow map $X_{s,t}(x)$, a KFM has the form
$X^{\operatorname{KFM}}_{s,t}(x) = x + M\,\Psi(\Lambda, t-s)\,\Phi(x,s)$.
Here, $\Phi$ is a learned feature map that depends only on the state
$x$ and the start time $s$, $\Lambda$ is a learned diagonal matrix
that represents the Koopman spectrum, $\Psi(\Lambda,t-s)$ is a
diagonal matrix given in closed form, and $M$ is a learned matrix of
Koopman modes.  The end time $t$ enters only through $\Psi$,
cf. Figure~\ref{fig:architecture}.

\paragraph{Related Work:}
Consistency models \citep{YS-PD-MC-IS:23} learn a one-time map from
any initial time $s$ to the data endpoint $t = 1$, by distillation or,
with the techniques of \citet{YS-PD:24}, directly from
data. \citet{CL-YS:25} scale this to billion-parameter models by
stabilizing the time conditioning and loss weighting.  Consistency
trajectory models \citep{DK-CHL-WHL-NM-YT-TU-YH-YM-SE:24} first
learned the full two-time map, and \citet{NB-MA-EVE:24,NB-MA-EVE:25}
give the framework this paper builds on. It contains the Lagrangian,
Eulerian and Progressive self-distillation objectives, and it recovers
consistency, shortcut \citep{KF-DH-SL-PA:25} and progressive
distillation \citep{TS-JH:22} models as special cases.  MeanFlow and
Improved MeanFlow \citep{ZG-MD-XB-JK-KH:25,ZG-YL-ZW-ES-JK-KH:26} are
variants of the ESD objective that achieve competitive 1-NFE image
generation results.

Koopman theory has also been applied to generative modeling in
\citet{NB-IN-ME-HZ-OA:25}, \citet{ET-AS-LM-JG-EP-MO:25}, and
\citet{HB-WD-DZ:25}. Their emphasis is on exploiting the spectral
structure of the Koopman operator to interpret the learned
models. Each distills a pretrained diffusion or flow model to find a
Koopman representation of the dynamics, and thus cannot be trained
from scratch. In robotics,
\citet{CY-GW-KK-SY-JY-FF-HC-XZ-RC-YZ-YH-XL:26} build a one-step
generative control policy that is motivated by Koopman
theory. However, the dependence of the policy on the generation time
is left unstructured.

\paragraph{Statement of contributions:} 
We analyze flow map matching through the lens of Koopman operator
theory. We provide a characterization of which flow maps admit an
exact finite-dimensional Koopman representation. Next, we introduce
KFMs and show that under the KFM parametrization, the LSD, ESD and PSD
residuals are all derived from a single self-consistency metric
(Theorem~\ref{prop:self-consistency} and
Proposition~\ref{prop:residuals}). They differ only in whether this
metric is evaluated over finite time intervals or in the infinitesimal
limit.  We train several self-distillation objectives and their KFM
counterparts from scratch. At matched training budget and backbone
size, we observe that the KFM versions provide highly competitive
sample quality for image generation tested on the CIFAR-10 and
CelebA-HQ datasets (Table~\ref{tab:scratch}). Moreover, we use the
Koopman modes of the learned KFM for CelebA-HQ to interpret how it
generates an image. These results answer (Q\ref{q:flowmap})
affirmatively: we are indeed able to learn KFMs with both interpretability and competitive sample quality. We attribute these performance gains to the principled foundation upon which KFMs are built rooted in Koopman operator and systems theory.
%
%


\section{Background}
\label{sec:background}

We cover here the required background on generative models, flow
matching, flow maps, and Koopman operators. This will set up the
notation for the rest of the paper.

\paragraph{Flow matching.}
Suppose we are given samples
$x^{(1)},x^{(2)}, \dots, x^{(N)} \sim q_1$ from an unknown data
distribution $q_1$ on $\R^d$.  Flow matching
\citep{YL-RC-HBH-MX-ML:23} builds a generative model by constructing a
time-varying ODE (assuming existence and uniqueness of solutions)
%
%
\begin{equation}
  \dot x_t = u_t(x_t), \qquad t\in[0,1],
  \label{eq:fm-ode-main}
\end{equation}
whose velocity field $u_t(x_t)$ is such that an initial
condition $x_0\sim p_0$, flowed along \eqref{eq:fm-ode-main} from
$t=0$ to $t=1$, lands at a state $x_1$ that is distributed according
to~$q_1$.  The velocity field $u_t$ is not available in closed form
and has to be learned. 

This is done using a procedure called
{Conditional Flow Matching} (CFM) \citep{YL-RC-HBH-MX-ML:23}. For each data point $x_1\sim q_1$, one picks a conditional probability
path whose velocity is known. For example, the linear interpolant
$x_t=(1-t)x_0+t\,x_1$ with conditional velocity
$u_t(x_t\mid x_1)=x_1-x_0$ where $x_0 \sim p_0$ is
%
%
independent of $x_1$ (see Appendix \ref{app:cfm} for complete
details). CFM then trains a network $v^{\theta}_t$ by regressing onto
the conditional velocity $u_t(x_t \mid x_1)$ which minimizes
\begin{equation}
  \Lc_{\text{CFM}}(\theta)=\E_{t,\,x_0,\,x_1}\bigl\|v^{\theta}_t(x_t)-u_t(x_t \mid x_1)\bigr\|_2^2 , \,\, \text{where $t\sim\Uc[0,1]$, $x_0\sim p_0$, $x_1\sim q_1$.}
  \label{eq:cfm-main}
\end{equation}
Importantly, the gradients of \eqref{eq:cfm-main} coincide with those of a regression onto the unknown marginal velocity $u_t$, so its minimizer is exactly the marginal velocity \citep[Theorem~2]{YL-RC-HBH-MX-ML:23}.

Once the network is trained, new samples are generated by numerically integrating $\dot x_t=v^{\theta}_t(x_t)$ from $t=0$ to $t=1$. This is the main bottleneck of flow matching: each sample typically costs tens to hundreds of NFEs, which slows down inference.

\paragraph{Flow maps.} The \emph{two-time flow map}
$X_{s,t}:\R^d\to\R^d$ of \eqref{eq:fm-ode-main} is the unique smooth
function satisfying the condition $X_{s,t}(x_s)=x_t$ for all
$s,t\in[0,1]$, for every solution $x_t$ of \eqref{eq:fm-ode-main} that starts at $x_s$ at time $s$.
One can also define the average velocity $v_{s,t}: \R^d \to \R^d$ corresponding
%
%
to $X_{s,t}$ as
\begin{equation}
  v_{s,t}(x) :=
    \dfrac{X_{s,t}(x) - x}{t-s}, \qquad t \neq s,
  \label{eq:avg-vel-main}
\end{equation}
and $v_{s,s}(x) = \lim_{t \to s} \frac{X_{s,t}(x) - x}{t-s} = u_s(x)$. 
The limit exists because $X_{s,s}=\text{id}$ and $t\mapsto X_{s,t}(x)$ is differentiable. Thus, if $v_{s,t}$ is known, we can write the flow map as $X_{s,t}(x)=x+(t-s)v_{s,t}(x)$.

Now, given a two-time function $\tilde X_{s,t}$ and its corresponding $\tilde v_{s,t}$, defined according to \eqref{eq:avg-vel-main}, consider the dynamics $\dot{x}_t = \tilde v_{t,t}(x_t)$. \citet{NB-MA-EVE:25} show that 
$\tilde X_{s,t}$ is the flow map of this dynamics iff any of the following residuals vanishes identically:
\begin{equation}
\begin{aligned}
  &\text{Lagrangian:} && R^{L}_{s,t}(x)=\partial_t \tilde X_{s,t}(x)-\tilde v_{t,t}\bigl(\tilde X_{s,t}(x)\bigr),\\
  &\text{Eulerian:}   && R^{E}_{s,t}(x)=\partial_s \tilde X_{s,t}(x)+\partial_x \tilde X_{s,t}(x)\cdot \tilde v_{s,s}(x),\\
  &\text{Progressive:}  && R^{P}_{s,u,t}(x)=\tilde X_{s,t}(x)-\tilde X_{u,t}\bigl(\tilde X_{s,u}(x)\bigr),\quad u\in[s,t].
\end{aligned}
\label{eq:residuals-main}
\end{equation}
Thus, if $\tilde v_{t,t}=u_t$ on the diagonal ($s = t$), then enforcing any of the residuals ensures that $\tilde X_{s,t}$ is the flow map of \eqref{eq:fm-ode-main}, or $\tilde v_{s,t}$ is the average velocity of \eqref{eq:fm-ode-main}. 
Note that the diagonal condition $\tilde v_{t,t}=u_t$ can be enforced by CFM~\eqref{eq:cfm-main}. In practice, self-distillation trains a network $v^{\theta}_{s,t}$ from scratch by adding to the CFM loss \eqref{eq:cfm-main} the squared norm of one of these residuals on off-diagonal pairs $s<t$:
\begin{align}
  \Lc_{\text{SD}}(\theta)
  &=
    \E_{s,\,x_0,\,x_1}\bigl\|v^{\theta}_{s,s}(x_s)-u_s(x_s\mid
    x_1)\bigr\|_2^2+\E_{s<t,\,x_0,\,x_1}\bigl\|R^{\bullet,\theta}_{s,t}(x_s)\bigr\|_2^2, 
    \label{eq:sd-main}
\end{align}
where $x_1 \sim q_1, x_0 \sim p_0$, $R^{\bullet,\theta}$,
$\bullet\in\{L,E,P\}$, is the residual \eqref{eq:residuals-main} with
$(\tilde X_{s,t},\tilde v_{s,t})$ replaced by
$(X_{s,t}^{\theta},v_{s,t}^{\theta})$,
$X^{\theta}_{s,t}(x)=x+(t-s)v^{\theta}_{s,t}(x)$ and for $\bullet=P$
the expectation also runs over $u\sim\Uc[s,t]$. The variable $x_s$ in
the expectations is the stochastic interpolant \citep{MA-NB-EVE:25}
between $x_1$ and $x_0$.
The first term in~\eqref{eq:sd-main} fits the diagonal
$v^{\theta}_{t,t}$ to the marginal velocity. The second term
in~\eqref{eq:sd-main} makes the off-diagonal map consistent with its
own diagonal $v^{\theta}_{t,t}$.  Thus, the network bootstraps the
flow map from its own current predictions instead of distilling a flow matching model.  We restate improved Mean Flow (iMF), which is
another self-distillation objective, in
Appendix~\ref{sec:imf}.

The only structure these methods impose on $X^{\theta}_{s,t}$ is the
average-velocity form $X^{\theta}_{s,t}(x)=x+(t-s)v^{\theta}_{s,t}(x)$. Training a flow map
then involves training the network $v^{\theta}_{s,t}$ according to the
loss \eqref{eq:sd-main}, where $v^{\theta}_{s,t}$ is an unstructured
DiT conditioned on both times.  This paper instead proposes a specific
algebraic structure on the flow map based on insights from using
Koopman operator theory to learn unknown dynamical systems.

\paragraph{Koopman operators for time-varying systems.}

The Koopman operator \citep{BK:31,IM:05} is a linear operator acting on observables (scalar-valued functions) of an autonomous nonlinear dynamical system. For time-varying systems such as \eqref{eq:fm-ode-main}, we treat time as a new state variable and define an extended autonomous system. 
\begin{equation}
\dot x=u_s(x), \, \dot s=1, \,\text{ on the extended state space $(x,s)\in\R^d\times\R$}.
\label{eqn:dynamics_extended}
\end{equation}
See Appendix \ref{sec:koopman-flow maps} for a complete treatment. 
Its flow over a duration $\tau$ is
$(x,s)\mapsto(X_{s,s+\tau}(x),\,s+\tau)$.  The {extended Koopman operators} $\left\{\mathcal{K}^{\tau}_{\text{ext}}: \mathcal{F} \to \mathcal{F} \right\}_{\tau \in \mathbb{R}_{\geq 0}}$ associated with \eqref{eqn:dynamics_extended} 
act on an observable function $f:\R^d\times\R\to\C$. Here $\mathcal{F}$ is an infinite-dimensional function space and the action of $\mathcal{K}^{\tau}_{\text{ext}}$ on $f \in \mathcal{F}$ is defined as
$\bigl(\mathcal{K}^{\tau}_{\text{ext}}f\bigr)(x,s):=f\bigl(X_{s,s+\tau}(x),\,s+\tau\bigr).$
The generator $\Lc_{\text{ext}}:  \cF \to \cF$ of the Koopman semigroup $\{ \mathcal{K}^{\tau}_{\text{ext}}\}$ is also a linear operator defined as  $\Lc_{\text{ext}}f = \lim_{\tau \to 0} (\mathcal{K}^{\tau}_{\text{ext}}f - f) / {\tau}$.
It acts on $C^1$ observables as $\Lc_{\text{ext}}f\;=\;\partial_s f+\nabla_x f\cdot u_s$. An eigenpair $\Lc_{\text{ext}}\phi=\lambda\phi$ evolves along trajectories
as $\mathcal{K}^{\tau}_{\text{ext}}\phi=e^{\lambda\tau}\phi$. Finding eigenfunctions of the Koopman generator will allow us to build flow maps for \eqref{eq:fm-ode-main}, as we will see in Section \ref{sec:koopman-param}. 
 
\paragraph{Finite-dimensional Koopman representations.}
Although the generator $\Lc_{\text{ext}}$ is linear, it acts on an
infinite-dimensional function space $\mathcal{F}$, so in practice it
must be approximated by a finite-dimensional operator. The standard
approach is a Galerkin approximation \citep{MK-IM:18}: choose a
finite-dimensional subspace $\cW \subset \mathcal{F}$ and set
$\Lc^{\text{approx}}_{\cW} = \mathcal{P}_{\cW}\,
\Lc_{\text{ext}}\big|_{\cW}: \cW \to \cW$, where $\mathcal{P}_{\cW}$
is the orthogonal projection onto $\cW$. We refer to $\cW$, or
equivalently to the matrix representation of
$\Lc^{\text{approx}}_{\cW}$ in a basis of $\cW$, as a
{finite-dimensional Koopman representation}. A useful representation
must satisfy two requirements. It must be \emph{expressive}: $\cW$
must contain the velocity field $u_s$ i.e.
\begin{equation}
  (u_s)_i \in \cW \quad \text{for all } i = 1, \dots, d,
  \label{eq:expressive-subspace}
\end{equation}
so that the dynamics can be recovered from the representation.
%
%
It must also be
\emph{accurate}: $\cW$ must be approximately invariant under
$\Lc_{\text{ext}}$, i.e.\
$\|\Lc_{\text{ext}} g - \mathcal{P}_{\cW}\Lc_{\text{ext}} g\|$ is
small for all $g \in \cW$, so that the linear evolution of observables
under $\Lc^{\text{approx}}_{\cW}$ closely tracks their true
evolution. Appendix~\ref{app:acc-exp} quantifies both requirements and
shows that they can conflict. Finding such a representation is the
central problem of Koopman learning, and in general it can only be
achieved approximately \citep{MH-JC:23-csl,DS-JC:26-tac}.
%
%

\section{Koopman Flow Maps}
\label{sec:koopman}
In this section, we characterize the flow maps that admit an exact
finite-dimensional Koopman representation, and then derive the KFM
parametrization.

\subsection{When is a finite-dimensional Koopman representation exact?}

We introduce a {Time--State Separable} (TSS) structure on the flow map
and show that it is necessary and sufficient for the existence of an
exact finite-dimensional Koopman representation
of~\eqref{eq:fm-ode-main}.

\begin{definition}[Time-state separability]
  \label{def:tss}
  A vector-valued two-time function $Y_{s,t}(x)\in\C^d$ defined on the domain
  $\mathcal{D}(Y) \subset \R \times \R \times \R^d$ is {Time--State
    Separable (TSS)} if there exist an integer $r\ge 1$ and continuous
  functions $A:\R\to\C^{d\times r}$ and $B:\R^d\times\R\to\C^{r}$ such
  that
  \begin{equation}
    Y_{s,t}(x) \;=\; A(t-s)\,B(x,s)
    \qquad\text{for all $(s,t,x) \in \mathcal{D}(Y)$.}
    \label{eq:tss}
  \end{equation}
  The {TSS rank} of $Y$ is the smallest integer~$r$ for which such a
  factorization exists.
\end{definition}%

The simplest example is a linear time-invariant system $\dot x =
Fx$. Its flow map $X_{s,t}(x)=e^{F(t-s)}x$ is TSS of rank $d$, with
$A(\tau)=e^{F\tau}$ and $B(x,s)=x$.

Next, we define Koopman orbits, which allow us to connect TSS flow
maps and finite-dimensional Koopman representations.  For a continuous
vector-valued observable $g=(g_1,\dots,g_d)$, the Koopman orbit of $g$
is
\begin{equation}
  \mathcal{O}(g)\;:=\;\operatorname{span}\bigl\{\mathcal{K}^{\tau}_{\text{ext}}g_i\;:\;i=1,\dots,d,\ 
  \tau\in\R\bigr\}. 
  \label{eq:orbit-main}
\end{equation}
The orbit is invariant, because
$\mathcal{K}^{\sigma}_{\text{ext}}\mathcal{K}^{\tau}_{\text{ext}}g_i =
\mathcal{K}^{\sigma+\tau}_{\text{ext}}g_i$.  The orbit is also the
smallest invariant space containing~$g$.  Hence, $g$ lies in some
finite-dimensional Koopman invariant subspace if and only if
$\dim\mathcal{O}(g)<\infty$, and $\mathcal{O}(g)$ is then the smallest
one. The following result connects the orbit of the state
$\mathcal{O}(x):=\operatorname{span}\{\mathcal{K}^{\tau}_{\text{ext}}x_i:i = 1,\dots,d,\,\tau\in\R\}$ to a TSS flow map $X_{s,t}$.

\begin{theorem}[TSS flow maps and Koopman representations containing
  the velocity]
  \label{th:tss-equivalence-main}
  If $X_{s,t}$ is TSS of rank $r$ and a flow map of
  \eqref{eq:fm-ode-main}, then $\mathcal{O}(x)$ is a
  finite-dimensional Koopman representation of dimension at most $r$
  that is invariant under $\Lc_{\text{ext}}$ and contains the velocity
  field \eqref{eq:fm-ode-main}, as in \eqref{eq:expressive-subspace}.
  Conversely, if $\cW$ is a finite-dimensional Koopman invariant
  subspace of dimension $m$ that contains the velocity field of
  \eqref{eq:fm-ode-main}, then its corresponding flow map $X_{s,t}$ is
  TSS of rank at most $d+m$.
\end{theorem}
%
%

This result means that the dynamics \eqref{eq:fm-ode-main} admit an
exact finite-dimensional Koopman representation if and only if their
flow map is TSS. Not every flow map has this structure. For example, a
linear time-varying system $\dot x = F(t)x$ has the flow map
$\Phi_F(t,s)\,x$, where $\Phi_F$ is its state-transition matrix, which in general is not
TSS. For such systems, Theorem~\ref{th:tss-equivalence-main} implies
that every finite-dimensional Koopman representation is necessarily
approximate. Whether TSS flow maps are dense among continuous flow
maps, and hence whether this approximation can be made arbitrarily
accurate, is an open question.  In our experiments of
Section~\ref{sec:experiments}, we are able to learn approximate
Koopman representations with good generative performance. This
motivates a study of the approximation properties of
finite-dimensional Koopman representations, which we leave to future
work.
%

\subsection{The Koopman flow map (KFM)
  parametrization}\label{sec:koopman-param}

Theorem~\ref{th:tss-equivalence-main} characterizes which flow maps
admit a finite-dimensional Koopman representation. However, the
general TSS form \eqref{eq:tss} does not place any structure on $A$
and $B$. Here, we impose additional structure. Consider a
finite-dimensional Koopman representation $\cW$ such that the
restriction of $\Lc_{\text{ext}}$ to $\cW$ is diagonalizable. Then,
the lag dependence $A(t-s)$ can be written in closed form, which makes
the flow map cheap to evaluate for any lag. Diagonal state-space
structure of this kind is also central to modern deep state-space
sequence models. It was introduced in \citep{AG-AG-JB:22} and is used
in the Mamba architecture \citep{AG-TD:24}.

\begin{lemma}[Flow map in a Koopman eigenbasis, proof in
  Appendix~\ref{app:koopman-flow-map-proof}]
  \label{lem:koopman-flow-map}
  Consider the dynamics \eqref{eqn:dynamics_extended}. Let $\cW$ be a
  finite-dimensional subspace spanned by $m$ $\mathcal{C}^1$
  eigenfunctions of $\Lc_{\text{ext}}$,
  $\Lc_{\text{ext}}\phi_k=\lambda_k\phi_k$, collected as
  $\Phi=(\phi_1,\dots,\phi_m)^\top$ with
  $\Lambda=\operatorname{diag}(\lambda_1,\dots,\lambda_m)$. Suppose
  $\cW$ contains the velocity, i.e., $u_s(x)=M\,\Phi(x,s)$ for some
  $M\in\C^{d\times m}$. Then, the flow map of \eqref{eq:fm-ode-main}
  is given by
  \begin{equation*}
    X_{s,t}(x)=x+M\,\Psi(\Lambda,\tau)\,\Phi(x,s), \,\, \text{where}
  \end{equation*}
  $\Psi(\Lambda,\tau)=\int_0^{\tau}e^{\Lambda\sigma}\,\mathrm{d}\sigma
  =\operatorname{diag}\bigl(\psi(\lambda_i,\tau)\bigr)_{i = 1}^m$, $\psi(\lambda,\tau)=(e^{\lambda\tau}-1)/\lambda$ for
  $\lambda\neq0$ and $\psi(0,\tau)=\tau$.
\end{lemma}

Lemma~\ref{lem:koopman-flow-map} motivates the introduction of the
\emph{KFM parametrization}. In practice, the eigenpairs of
$\Lc_{\text{ext}}$ are unknown, so we treat $(M,\Lambda,\Phi)$ as a
trainable triple, and define the KFM as
\begin{equation}
  X^{\operatorname{KFM}}_{s,t}(x) := x+M\,\Psi(\Lambda,t-s)\,\Phi(x,s),
  \label{eq:kfm-def}
\end{equation}
Note that KFM is TSS of rank at most $d+m$, with
$A(\tau)=\bigl[\,I_d\mid M\Psi(\Lambda,\tau)\,\bigr]$ and
$B(x,s)=\bigl[\,x^{\top}\,\Phi(x,s)^\top\,\bigr]^\top$. The average
velocity \eqref{eq:avg-vel-main} of the KFM is
$ v^{\operatorname{KFM}}_{s,t}(x)=M\,\frac{\Psi(\Lambda,t-s)}{t-s}\,\Phi(x,s)
$ for $t \neq s$.  Since $\psi(\lambda,\tau)/\tau\to1$ as $\tau\to0$
for every $\lambda$, we have $\Psi(\Lambda,\tau)/\tau\to I_m$. The
diagonal velocity, defined by this limit, is therefore
$v^{\operatorname{KFM}}_{s,s}(x)=M\,\Phi(x,s)$.

\section{LSD, ESD and PSD through the Koopman lens}
Recall from Section~\ref{sec:background} that flow map matching
\citep{NB-MA-EVE:24,NB-MA-EVE:25} uses one of three self-distillation
losses, built from the Lagrangian $R^{L}_{s,t}$, Eulerian
$R^{E}_{s,t}$, and Progressive $R^{P}_{s,u,t}$ residuals
of~\eqref{eq:residuals-main}.  Under the KFM parametrization
\eqref{eq:kfm-def}, they become projections of self-consistency
metrics of the trainable triple $(M,\Lambda,\Phi)$ that closely mirror
the invariance-based objectives employed in Koopman learning
\citep{MH-JC:23-csl}.
%
%
In this section we first define these metrics and establish when they
vanish (Section~\ref{sec:self-consistency}), and then employ them to
give a unified Koopman perspective on these existing self-distillation
losses (Section~\ref{sec:koopman-losses}).

\subsection{Self-consistency of a candidate
  triple}\label{sec:self-consistency}
Given a dynamics, Lemma~\ref{lem:koopman-flow-map} identifies
conditions on eigenpair availability such that its flow map can be
written in closed form. Here, we look at the reverse question: given a
triple $(M,\Lambda,\Phi)$, with associated candidate KFM
$X^{\operatorname{KFM}}_{s,t}(x) = x + M \Psi(\Lambda, t-s) \Phi(x,s)$, is
there a dynamics that it corresponds to? Let $X^{\text{triple}}_{s,t}$ denote the two-time flow map of
\begin{equation}
  \dot x = M\,\Phi(x,s),
  \qquad
  \Lc_{\text{ext}}f = \partial_s f+\nabla_x f\cdot M\Phi,
  \label{eq:candidate-system}
\end{equation}
The triple $(M, \Lambda, \Phi)$ thus
produces two maps: $X^{\text{triple}}$, which is obtained by
integrating the induced dynamics \eqref{eq:candidate-system}, and $X^{\operatorname{KFM}}$, which
is available in closed form. Note that $X^{\operatorname{KFM}}$ need
not coincide with $X^{\text{triple}}$.
%
%
We introduce two self-consistency metrics that characterize when the
two-time maps $X^{\operatorname{KFM}}$ and $X^{\text{triple}}$ are equivalent
to each other.  To keep notation light, we reuse $\Lc_{\text{ext}}$ to
denote the Koopman generator of the induced dynamics
\eqref{eq:candidate-system}, not the true dynamics
\eqref{eqn:dynamics_extended}.

\begin{definition}[Self-consistency metrics]
  \label{def:metrics-main}
  For a candidate triple $(M,\Lambda,\Phi)$, the {finite-time metric}
  $\eta\in\C^m$ and the {infinitesimal metric} $r\in\C^m$ are defined
  as
  \begin{subequations}
    \begin{align}
      \eta(s,t;x)
      &:= e^{\Lambda(t-s)}\,\Phi(x,s) -
        \Phi\bigl(X^{\operatorname{KFM}}_{s,t}(x),t\bigr), 
        \label{eq:metrics_eta}
      \\
      r(x,s)
      &:= \Lc_{\text{ext}}\Phi(x,s) - \Lambda\,\Phi(x,s) =
        \partial_s\Phi(x,s)+\nabla_x\Phi(x,s)\cdot M\,\Phi(x,s)
        - \Lambda\,\Phi(x,s). 
        \label{eq:metrics_r}
    \end{align}
  \end{subequations}
\end{definition}

The finite-time metric $\eta$ compares the closed-form evolution
$e^{\Lambda (t-s)}\Phi$ that eigenfunctions {would} have with the
value $\Phi$ takes at the KFM-evolved point
$X^{\operatorname{KFM}}_{s,t}(x)$. The infinitesimal metric $r$ is the
eigenfunction equation for the candidate generator.  The two metrics
are linked by
$r(x,s)=-\partial_\tau\,\eta(s,s+\tau;x)\big|_{\tau=0}$. Hence, $r$ is
the infinitesimal version of $\eta$.

\begin{theorem}[Self-consistency, proof in Appendix
  \ref{sec:self-consistency-invariance-proximity}]
  \label{prop:self-consistency}
  Let $(M,\Lambda,\Phi)$ be a candidate triple with $\Phi(x,s)$
  continuously differentiable in all arguments. Denote the candidate
  KFM $X^{\operatorname{KFM}}$, induced flow $X^{\text{triple}}$ and generator
  $\Lc_{\text{ext}}$ as in \eqref{eq:candidate-system}. Consider the
  statements (i) 
  $\eta\equiv0$, for all admissible $(x,s)$ and all $\tau\ge0$, (ii)
  $\Lc_{\text{ext}}\phi_k=\lambda_k\phi_k$ for all $k=1,\ldots,m$,
  i.e., $r\equiv0$, for all admissible $(x,s)$, and (iii)
  $X^{\operatorname{KFM}}_{s,t}=X^{\text{triple}}_{s,t}$, i.e., the KFM is the
  exact flow map of the induced dynamics \eqref{eq:candidate-system}.
  Then (i)$\Leftrightarrow$(ii)$\Rightarrow$(iii). If $M$ has full
  column rank, then (iii)$\Rightarrow$(i), so all three are
  equivalent.
\end{theorem}

Theorem~\ref{prop:self-consistency} states that one metric vanishes if
and only if the other does too, and then the candidate triple is a
Koopman representation of its induced dynamics (we refer to such
triplets as self-consistent).  Thus, minimizing either metric is a
natural training objective for a KFM.

\subsection{LSD, ESD and PSD through the Koopman
  lens}\label{sec:koopman-losses}

Here we show that the three self-distillation losses obtained
from~\eqref{eq:sd-main} are all projections of the finite-time and
infinitesimal metrics.

\tikzset{
  tl/.style={baseline={(0,-0.5ex)}, x=0.85cm, y=1cm, font=\scriptsize,
             execute at begin picture={\useasboundingbox (-1.0,-0.3) rectangle (3.35,0.34);}},
  seen/.style={kfmorange, line width=1.6pt},
  carried/.style={gray!70, line width=1.1pt, dash pattern=on 3pt off 2pt},
  tick/.style={black!70, line width=0.6pt},
  loss/.style={left=7pt, font=\scriptsize\bfseries\upshape, text=kfmline}}
\newcommand{\tlticks}[1]{%
  \foreach \p/\l in {#1} {\draw[tick] (\p,-0.07) -- (\p,0.07);
    \node[below=1pt, inner sep=0pt] at (\p,-0.07) {$\l$};}}

\begin{proposition}[Residual identities; Proof in
  Appendix~\ref{sec:connections-lsd-esd}]
  \label{prop:residuals}
  Consider the KFM $X^{\operatorname{KFM}}_{s,t}$ and corresponding
  $v^{\operatorname{KFM}}_{s,t}$ as in \eqref{eq:kfm-def}.  Let $\eta$ and $r$
  be defined as in \eqref{eq:metrics_eta}--\eqref{eq:metrics_r}. Then,
  the three self-distillation residuals \eqref{eq:residuals-main} ~for
  $(X^{\operatorname{KFM}}_{s,t},v^{\operatorname{KFM}}_{s,t})$ are given by
    \begin{align*}
      R^{L}_{s,t}(x) &= M\,\eta(s,t;x),
      &&\begin{tikzpicture}[tl]
        \node[loss] at (0,0) {LSD};
        \draw[seen] (0,0) -- (3.2,0);
      \node[above=2pt] at (1.6,0) {$\eta(s,t;x)$};
      \tlticks{0/s,3.2/t}
    \end{tikzpicture}\\
      R^{E}_{s,t}(x) &= M\,\Psi(\Lambda,t-s)\,r(x,s),
      &&\begin{tikzpicture}[tl]
        \node[loss] at (0,0) {ESD};
        \draw[carried] (0,0) -- (3.2,0);
        \fill[kfmline] (0,0) circle (2.6pt);
      \node[above=3pt] at (0.25,0) {$r(x,s)$};
      \node[above=2pt] at (2.1,0) {$\Psi(\Lambda,t{-}s)$};
      \tlticks{3.2/t}
      \node[below=1pt, inner sep=0pt] at (0,-0.1) {$s$};
    \end{tikzpicture}\\
      R^{P}_{s,u,t}(x) &= M\,\Psi(\Lambda,t-u)\,\eta(s,u;x).
      &&\begin{tikzpicture}[tl]
        \node[loss] at (0,0) {PSD};
        \draw[seen] (0,0) -- (1.5,0);
        \draw[carried] (1.5,0) -- (3.2,0);
        \node[above=2pt] at (0.75,0) {$\eta(s,u;x)$};
        \node[above=2pt] at (2.35,0) {$\Psi(\Lambda,t{-}u)$};
        \tlticks{0/s,1.5/u,3.2/t}
      \end{tikzpicture}
    \end{align*}
  \end{proposition}
\noindent  
Hence, under the KFM parametrization, the existing self-distillation
residuals of \citet{NB-MA-EVE:25} do penalize projections of the
self-consistency metrics $\eta$ and $r$. As the timelines on the right
show, each residual evaluates a metric, carries it to the end time $t$
through $\Psi(\Lambda,\cdot)$ where needed, and maps the result to the
state space by a projection through $M$.

The same lens can be applied to improved Mean Flow
(iMF)~\citep{ZG-YL-ZW-ES-JK-KH:26}, whose objective is a modification
of the ESD residual. Under the KFM parametrization this term is
expressed through the self-consistency metric $r$ (see
Appendix~\ref{sec:kimf}).

\section{Training KFMs}
\label{sec:experiments}

\begin{table}[t]
  \centering
  \footnotesize
  \setlength{\tabcolsep}{0pt}
  \renewcommand{\arraystretch}{0.95}
  \begin{tabular*}{\linewidth}{@{\extracolsep{\fill}} l r r rrrrrr c r r rrrrrr @{}}
    \toprule
    & \multicolumn{8}{c}{CIFAR-10} && \multicolumn{8}{c}{CelebA-HQ} \\
    \cmidrule(lr){2-9}\cmidrule(lr){11-18}
    NFE & s/step & Params & 1 & 2 & 4 & 8 & 16 & 64 && s/step & Params & 1 & 2 & 4 & 8 & 16 & 64 \\
    \midrule
    LSD & 0.66 & 33.0M & 17.50 & 9.58 & 7.25 & 7.20 & 7.09 & 5.87 &  & 0.45 & 130.3M & 19.90 & 14.13 & 11.91 & 10.80 & 10.45 & 9.98 \\
    \kLSD{} (ours) & \textbf{0.43} & 32.7M & {8.99} & {7.73} & {7.97} & {7.06} & {6.21} & {5.82} &  & \textbf{0.31} & 129.5M & 11.63 & 8.83 & 7.73 & 7.27 & 6.97 & 7.14 \\
    \cmidrule(lr){1-18}
    iMF & 0.56 & 33.0M & {\textbf{8.36}} & {5.36} & {4.87} & {4.75} & {4.72} & {4.67} &  & 0.51 & 130.3M & \textbf{8.54} & 6.80 & 6.56 & 6.46 & 6.30 & 6.13 \\
    \kiMF{} (ours) & 0.49 & 32.7M & {8.73} & {\textbf{4.96}} & {\textbf{4.77}} & {\textbf{4.40}} & {\textbf{4.19}} & {\textbf{3.99}} &  & 0.41 & 129.5M & 8.98 & \textbf{6.11} & \textbf{5.63} & \textbf{5.55} & \textbf{5.60} & \textbf{5.71} \\
    \bottomrule
  \end{tabular*}
  \caption{FID scores ($\downarrow$, 50k samples, uniform schedule) at matched budget. ``s/step" is the wall-clock time in seconds of one training gradient step on a batch. Bold marks the best value in each column.}
  \label{tab:scratch}
\end{table}

A KFM is trained with the same two-term objective \eqref{eq:sd-main}
as an unstructured flow map. The triple $(M,\Lambda,\Phi)$, where $M$
and $\Lambda$ are constant matrices and $\Phi$ is a neural network
(typically a DiT), is learned jointly.  On the diagonal, the KFM
velocity is $v^{\operatorname{KFM}}_{t,t}=M\Phi(\cdot,t)$, so
conditional flow matching regresses $M\Phi$ onto the conditional
velocities.  Off the diagonal, one of the three residuals penalizes
the self-consistency metrics. Formally,
\begin{equation}
  \Lc_{\operatorname{KFM}}(M,\Lambda,\Phi)
  =
  \underbrace{\E_{t,\,x_0,\,x_1}\bigl\|M\Phi(x_t,t)-u_t(x_t\mid x_1)\bigr\|_2^2}_{\text{on-diagonal (CFM): expressivity}}
  +
  \underbrace{\E_{s<t,\,x_0,\,x_1}\bigl\|R^{\bullet}_{s,t}(x_s)\bigr\|_2^2}_{\text{off-diagonal (self-consistency): accuracy}},
  \label{eq:kfm-loss}
\end{equation}
where $R^{\bullet}$, $\bullet\in\{L,E,P\}$, is $M\eta(s,t;x_s)$,
$M\Psi(\Lambda,t-s)\,r(x_s,s)$ or $M\Psi(\Lambda,t-u)\,\eta(s,u;x_s)$
(cf. Proposition~\ref{prop:residuals}). The two terms mirror the two
requirements of Koopman learning from Section~\ref{sec:koopman}: the
first drives $\operatorname{span}\Phi$ towards {expressivity},
pulling $M\Phi$ towards the marginal velocity, and the second drives
it towards {accuracy}, pushing the metrics towards zero and hence, by
Theorem~\ref{prop:self-consistency}, $\operatorname{span}\Phi$ towards
invariance under the generator.

\paragraph{Structural advantages of the KFM parametrization.}
The LSD objective under the KFM parametrization (\kLSD) does not
involve any $\nabla_x \Phi$ or $\partial_s \Phi$ terms which
significantly improves training speed ($1.5 \times$ faster than LSD in Table \ref{tab:scratch}) and
training stability. Also, a single evaluation of $\Phi(x,s)$ can be
used to obtain $X^{\operatorname{KFM}}_{s,t}(x)$ for multiple end
times $t$ with minimal additional computational overhead. This
property can be exploited for fine-tuning or other post-training
optimization.

\paragraph{Experiments.}
We compare unstructured flow maps against their KFM counterparts under
the LSD and iMF self-distillation losses.  All models are trained from
scratch on class-conditional CIFAR-10 $32{\times}32$ \citep{AK:09} and
unconditional CelebA-HQ \citep{TK-TA-SL-JL:18} $256{\times}256$, a
high-resolution subset of CelebA \citep{ZL-PL-XW-XT:15}.  Within each
pair, the data, backbone, loss and training budget are matched, so the
improvement can be attributed to the parametrization of the flow map.
We evaluate sample quality with the Fr\'echet Inception Distance (FID;
lower is better) \citep{MH-HR-TU-BN-SH:17}. As Table \ref{tab:scratch} shows, \revision{KFMs achieve competitive 1-NFE performance and provides improved generation compared to its unstructured counterparts for every loss, on both datasets, as the NFEs grow.} 
%
%
Specifically, \kiMF~obtains the best generative
performance throughout our experiments. Full training details are
given in Appendix~\ref{app:training-details}.\footnote{The code is
  available at
  \url{https://github.com/dhruvshah0208/koopman-flow-maps}.}

\begin{figure}[t]
  \centering
  \begin{minipage}[c]{0.55\linewidth}\centering
    \includegraphics[width=\linewidth]{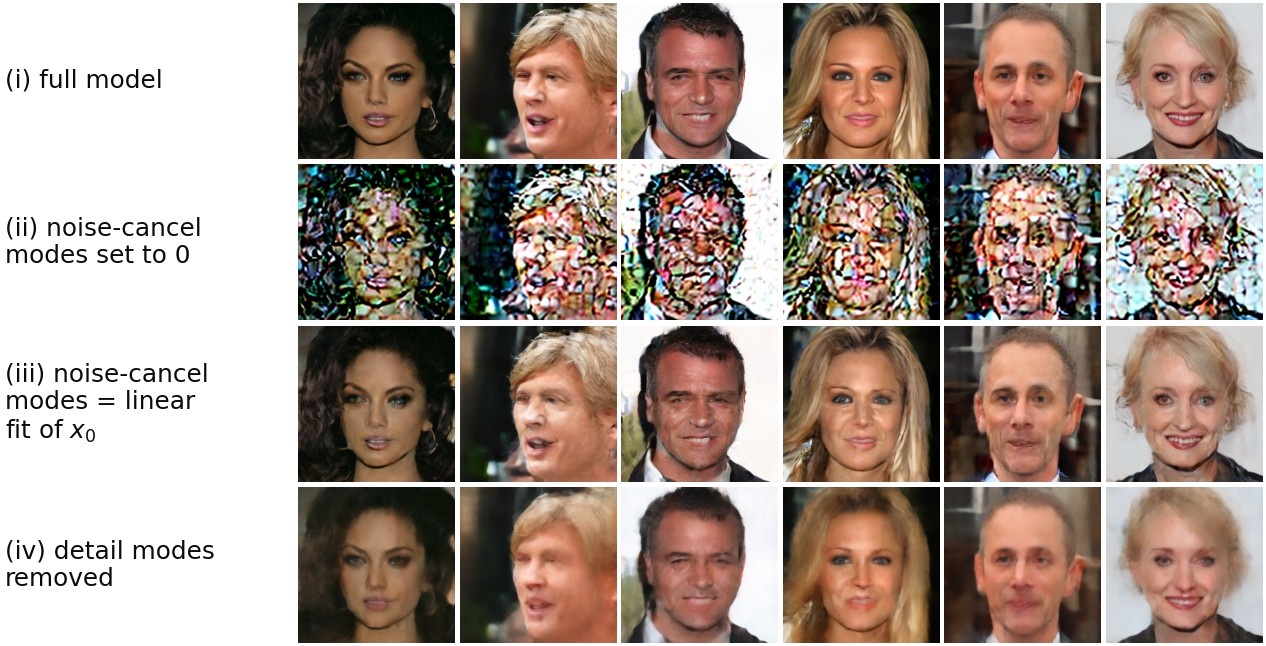}
  \end{minipage}\hfill
  \begin{minipage}[c]{0.42\linewidth}
    \caption{Ablation of Koopman mode classes in one-step \kiMF{} on
    CelebA-HQ. Rows: (i) full model, (ii) noise-canceling modes set to
    zero, (iii) noise-canceling modes replaced by a linear function of the
    noise $x_0$, (iv) detail modes removed. Each column uses the same noise
    sample.}
    \label{fig:modes-ablation}
  \end{minipage}
\end{figure}

\section{Interpreting the Koopman modes of a trained
  KFM}\label{sec:modes}


In this section, we focus on the one-step \kiMF{} model for CelebA-HQ
from Table~\ref{tab:scratch} and exploit the KFM structure to
interpret what the generative model has learned. Given an observable,
such as the approximate marginal velocity
$u_s(x) \approx v^{\operatorname{KFM}}_{s,s}(x)$, Koopman mode
decomposition \citep{IM:05} expresses this observable as a linear combination of
Koopman eigenfunctions. The vector coefficients of this expansion are
called the Koopman modes.
%
%
Each mode's eigenfunction evolves over time
based on its eigenvalues.  Notice that the KFM \eqref{eq:kfm-def} is
indeed a Koopman mode decomposition of
$v^{\operatorname{KFM}}_{s,s}$. For the \kiMF{} model, the learned
$\Phi$ has $769$ eigenfunctions per token; we exclude the constant mode ($\lambda = 0$) and analyze the remaining $768$, with eigenfunctions $\phi_k$ and eigenvalues
$\lambda_k$. With $m_k$ the $k$-th column of $M$, \eqref{eq:kfm-def}
gives $X^{\operatorname{KFM}}_{0,1}(x_0)=x_0+\sum_k c_k(x_0)$, where
$c_k(x_0):=\psi(\lambda_k,1)\,m_k\,\phi_k(x_0,0)$. Each sample is thus
a sum of mode contributions $c_k$, which can be measured or removed
one at a time. We sort the modes into four classes
(Table~\ref{tab:modes}, Appendix~\ref{app:modes-details}).

\begin{figure}[ht]
  \centering
  \includegraphics[width=0.7\linewidth]{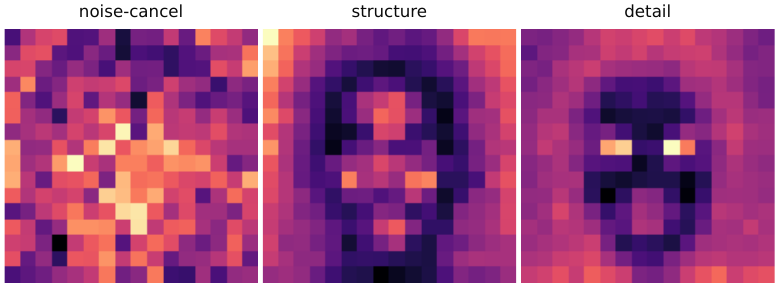}
  \caption{Mean output energy per token of each class over 200
    samples, on the $16\times16$ token grid. The spatial distribution
    of energy is visually interpretable for each class.}
  \label{fig:modes-maps}
\end{figure}

\smallskip
\noindent
\textbf{Dead modes.} The energy $E_k$ of mode $k$ is the mean squared
norm of $c_k$ over tokens and $1000$ noise samples
\eqref{eq:mode-energy-main}, Appendix~\ref{app:modes-details}. The energies form two groups about five
orders of magnitude apart, and we call the $322$ modes with
$E_k<10^{-5}$ dead (Figure~\ref{fig:modes-hist}, Appendix~\ref{app:modes-details}). Removing them
changes the generated latents by $0.17\%$, with no visible change in
the samples (Figure~\ref{fig:modes-dead}, Appendix~\ref{app:modes-details}). \textbf{Noise-canceling
  modes.} Among the remaining modes, we call mode $k$ noise-canceling
if a least-squares affine fit of $\phi_k$ to the noise at the same
token explains more than half of its variance, i.e., $R_k^2>1/2$ in
\eqref{eq:noise-r2}, Appendix~\ref{app:modes-details}. There are $60$ such modes and they carry $62\%$
of the total energy. Setting them to zero leaves the noise in the
sample, while replacing them by their affine fit restores the clean
sample (Figure~\ref{fig:modes-ablation}(ii) and
(iii)). \textbf{Structure and detail modes.} Since the $k$-th term
grows as $e^{\text{Re}\,\lambda_k\tau}$ along a trajectory,
$\text{Re}\,\lambda_k$ sets how fast the mode acts, and we use it to
classify the remaining modes as slow or fast. The $266$ slow modes
($\text{Re}\,\lambda_k\le2$) produce a smooth face with its identity,
pose and lighting. We call them structure modes. The $120$ fast modes
($\text{Re}\,\lambda_k>2$) add hair, skin texture and sharp eyes, and
removing them leaves a smooth version of the same face. We call them
detail modes. See Figure~\ref{fig:modes-ablation}(iv) and
Figure~\ref{fig:modes-detail-scale}, Appendix~\ref{app:modes-details}.  \textbf{Spatial structure.}
Figure~\ref{fig:modes-maps} gives the mean distribution of energy of
each class on the token grid. The energy of the structure modes
follows the layout of the face. For the detail modes, energy
concentrates at the eyes and the hair. The noise-canceling modes show
no facial pattern.

\section{Conclusion}\label{sec:conclusion}

We have introduced Koopman Flow Maps, a structured parametrization for
building few-step generative models. KFMs recast the standard
self-distillation objectives as projections of self-consistency
metrics, and achieve competitive generative performance over unstructured flow maps when trained from scratch. More broadly, this work links
Koopman operator theory and flow map matching, and opens up several
exciting directions for research.  First, our experiments use small
models and datasets. We hypothesize that the benefit of the Koopman
structure grows with the difficulty of the generation task, and
testing KFMs at larger scale is a natural next step. Second, our
proposal here is circumscribed to the parametrization of the flow
map. KFMs are trained with standard flow map losses and do not yet
exploit learning algorithms developed for Koopman-based
approximations, such as subspace-invariance objectives. In fact, the
connection runs in both directions: it would be interesting to
ascertain whether objectives such as LSD and iMF, applied with
Diffusion Transformers, improve Koopman learning for dynamical systems
used in control engineering.  Finally, the Koopman modes of a KFM give
a way to inspect what a generative model has learned and we intend to
exploit this for applications in biology, robotics, and control.

\newpage
\subsection*{Generative AI Use}
We used generative AI tools to help set up the simulation experiments
and to polish the writing.

\acks{We would like to thank Sheel Shah and Chinmay Talegaonkar for
  helpful discussions.  This work used resources available through the
  National Research Platform (NRP) at the University of California,
  San Diego. }
%
%

%
%
\bibliography{../bib/alias,../bib/Main-add,../bib/JC,../bib/Main}
\newpage
\appendix
\newcommand{\appidxsec}[2]{\noindent\hyperref[#1]{\textbf{\ref*{#1}\quad #2}}\dotfill\pageref{#1}\par\smallskip}
\newcommand{\appidxsub}[2]{\noindent\hspace*{1.5em}\hyperref[#1]{\ref*{#1}\quad #2}\dotfill\pageref{#1}\par}
\section*{Contents of the Appendix}
\appidxsec{app:cfm}{Conditional Flow Matching}
\appidxsec{sec:imf}{Improved MeanFlow as Eulerian self-distillation}
\appidxsec{sec:koopman-flow maps}{Koopman operators and connections to flow maps}
\appidxsub{sec:koopman-autonomous}{Basic definitions of Koopman operators}
\appidxsub{app:acc-exp}{Building finite-dimensional Koopman approximations}
\appidxsub{app:tss-proof}{Time--state separability and finite-dimensional Koopman representations}
\appidxsub{app:koopman-flow-map-proof}{Proof of the flow map in a Koopman eigenbasis}
\appidxsub{sec:self-consistency-invariance-proximity}{Proof of the self-consistency theorem}
\appidxsub{sec:connections-lsd-esd}{Proof of the residual identities}
\appidxsub{sec:kimf}{Improved mean flow through the Koopman lens}
\smallskip
\appidxsec{app:training-details}{Training and evaluation details}
\appidxsec{app:modes-details}{Interpreting the Koopman modes of a trained KFM}

\section{Conditional Flow Matching}
\label{app:cfm}

We summarize conditional flow matching (CFM) \citep{YL-RC-HBH-MX-ML:23}, following the notation of the main text.

\paragraph{Probability paths and marginal velocities.}
A probability path $\{p_t\}_{t\in[0,1]}$ is a time-indexed family of probability densities. A time-dependent velocity field $u_t$ generates a probability path $\{p_t\}_{t\in[0,1]}$ if the pushforward of $p_0$ under the flow of $\dot x_t = u_t(x_t)$ equals $p_t$ for every $t$. If $u_t$ is locally Lipschitz in $x$ and integrable in $t$, then $u_t$ generates $p_t$ if and only if the pair satisfies the continuity equation
\begin{equation}
  \partial_t p_t + \nabla\!\cdot\!\left(p_t\, u_t\right) = 0
  \label{eq:app-continuity}
\end{equation}
in the weak sense \citep[Prop.~8.1.8]{LA-NG-GS:08}; see also \citep[Thm.~2]{YL-etal:24}.
Flow matching seeks a probability path with $p_0$ the source distribution and $p_1 = q_1$ the target distribution. CFM builds this path as a mixture of simpler conditional paths. For each data point $x_1$, let $p_t(\cdot\mid x_1)$ be a conditional path with $p_0(\cdot\mid x_1)=p_0$ and $p_1(\cdot\mid x_1) \approx \delta_{x_1}(\cdot)$, generated by a known conditional velocity $u_t(\cdot\mid x_1)$. The marginal path and the marginal velocity are
\begin{equation}
  p_t(x) = \int p_t(x\mid x_1)\, q_1(x_1)\,\text{d}x_1, \qquad
  u_t(x) = \int u_t(x\mid x_1)\,\frac{p_t(x\mid x_1)\, q_1(x_1)}{p_t(x)}\,\text{d}x_1 .
  \label{eq:app-marginal}
\end{equation}
In words, $u_t(x)=\E\bigl[u_t(x_t\mid x_1)\mid x_t = x\bigr]$ is the conditional expectation. Averaging the conditional continuity equations over $q_1$ shows that $u_t$ generates $p_t$ \citep[Theorem~1]{YL-RC-HBH-MX-ML:23}. Its endpoints are $p_0$ and $q_1$, so $u_t$ is indeed the target velocity. However, \eqref{eq:app-marginal} is an integral over the entire data distribution, so $u_t$ cannot be evaluated directly.

\paragraph{From marginal to conditional regression.}
The flow matching objective 
$$\Lc_{\text{FM}}(\theta) = \E_{t,\,x_t\sim p_t}\|v^\theta_t(x_t) - u_t(x_t)\|_2^2$$
is therefore intractable. Expanding the square shows that it differs from the CFM objective \eqref{eq:cfm-main} only by a term independent of $\theta$:
$\Lc_{\text{FM}}(\theta) = \Lc_{\text{CFM}}(\theta) + C .$ Hence $\nabla_\theta\Lc_{\text{FM}} = \nabla_\theta\Lc_{\text{CFM}}$ \citep[Theorem~2]{YL-RC-HBH-MX-ML:23}. With sufficient capacity, the minimizer of the tractable objective is $v^\theta_t = u_t$.

\paragraph{The linear interpolant.}
The Gaussian conditional path $p_t(x\mid x_1) = \mathcal{N}\bigl(x;\, t x_1,\, (1-t)^2 I\bigr)$ with $p_0 = \mathcal{N}(0,I)$ is a common choice. Samples from this path are given by $x_t = (1-t)x_0 + t x_1$ with $x_0\sim p_0$. The generating conditional velocity is
\begin{equation}
  u_t(x\mid x_1) = \frac{x_1 - x}{1-t},
  \quad\text{so that}\quad
  u_t(x_t\mid x_1) = x_1 - x_0 .
  \label{eq:app-linear}
\end{equation}
Training then reduces to sampling $t\sim\mathcal{U}[0,1]$, $x_0\sim p_0$ and $x_1\sim q_1$, forming $x_t$, and regressing $v^\theta_t(x_t)$ onto $x_1 - x_0$. 
\section{Improved MeanFlow as Eulerian self-distillation}
\label{sec:imf}
MeanFlow (MF) \citep{ZG-MD-XB-JK-KH:25} and improved MeanFlow (iMF)
\citep{ZG-YL-ZW-ES-JK-KH:26} train the average-velocity network $v^{\theta}_{s,t}$ by minimizing a residual that is closely related to the ESD residual \citep{NB-MA-EVE:25}. We restate their objective in our notation. For the flow $\dot{x}_s = u_s(x_s)$ with flow map $X_{s,t}(x_s) = x_t$, the average velocity is
\begin{equation}
  v_{s,t}(x_s) = \frac{X_{s,t}(x_s) - x_s}{\tau} = \frac{1}{\tau}\int_{s}^{t} u_\sigma(x_\sigma)\, d\sigma, \qquad \tau = t - s.
\end{equation}
Multiplying by $\tau$ and differentiating along the trajectory with respect to $s$ gives
\begin{equation}
\frac{d}{ds} \bigl[(t-s)\,v_{s,t}(x_s)\bigr] = -v_{s,t}(x_s) + \tau \bigl[\partial_s v_{s,t} + \partial_x v_{s,t} \cdot u_s \bigr](x_s) = -u_s(x_s).
\end{equation}
This is the average velocity identity. iMF enforces this by minimizing the squared norm of
\begin{equation}
  R^{\text{iMF}}_{s,t}(x, x_1)\;=\;
  v^{\theta}_{s,t}(x) - u_s(x \mid x_1) -\tau\,\sg\bigl\{\partial_s v^{\theta}_{s,t}(x)+\partial_x v^{\theta}_{s,t}(x)\cdot v^{\theta}_{s,s}(x)\bigr\},
  \label{eq:imf_residual}
\end{equation}
where $\sg$ is the stop-gradient operator and the unknown marginal velocity $u_s$ is replaced by the conditional velocity $u_s(x\mid x_1)$ in the first term and by the learned diagonal $v^{\theta}_{s,s}$ inside $\sg$.

\paragraph{Connection to ESD.} Differentiating $X_{s,t}(x) = x + \tau v_{s,t}(x)$ gives $\partial_s X_{s,t} = \tau\, \partial_s v_{s,t} - v_{s,t}$ and $\partial_x X_{s,t} = I_d + \tau\, \partial_x v_{s,t}$. Hence the term inside the stop-gradient in \eqref{eq:imf_residual} is
\begin{equation}
\tau\bigl[\partial_s v^{\theta}_{s,t} + \partial_x v^{\theta}_{s,t} \cdot v^{\theta}_{s,s}\bigr] = v^{\theta}_{s,t} - v^{\theta}_{s,s} + \bigl[ \partial_s X^{\theta}_{s,t} + \partial_x X^{\theta}_{s,t} \cdot v^{\theta}_{s,s}\bigr] = v^{\theta}_{s,t} - v^{\theta}_{s,s} + R^{E}_{s,t},
\label{eq:imf-esd}
\end{equation}
so the stop-gradient target of iMF is built from the ESD residual $R^{E}_{s,t}$. iMF is therefore ESD with the diagonal anchored to the conditional velocity rather than to a pretrained teacher. At $\tau=0$ the residual reduces to plain conditional flow matching \eqref{eq:cfm-main}.

\section{Koopman operators and connections to flow maps}
\label{sec:koopman-flow maps}

In this section, we will introduce the basic definitions of Koopman operators for time-varying systems and its connection to flow maps.

\subsection{Basic definitions of Koopman operators}
\label{sec:koopman-autonomous}

\paragraph{Autonomous systems.}
Let $F:\R^n\to\R^n$ be locally Lipschitz and let $\xi^t$ denote the flow of
the autonomous ODE $\dot y=F(y)$, so that $\xi^0=\text{id}$ and
$\xi^{t}\circ\xi^{t'}=\xi^{t+t'}$.  The {Koopman operators}
$\{\mathcal{K}^t\}_{t\ge0}: \mathcal{F} \to \mathcal{F}$ act on observables $\mathcal{F} \ni f:\R^n\to\R$ by composition with the
flow:
\begin{equation}
  \bigl(\mathcal{K}^t f\bigr)(y)\;:=\;f\bigl(\xi^t(y)\bigr),
  \label{eq:koopman-auto}
\end{equation}
where $\mathcal{F}$ is an infinite-dimensional function space that is invariant under $\mathcal{K}^t$ for all $t \geq 0$. 
Each $\mathcal{K}^t$ is linear even when $F$ is nonlinear, and the group property of the
flow makes $\{\mathcal{K}^t\}_{t\ge0}$ a semigroup, $\mathcal{K}^t\mathcal{K}^{t'}=\mathcal{K}^{t+t'}$.  The
{Koopman generator} is defined as a linear operator $\mathcal{L}: \mathcal{F} \to \mathcal{F}$ s.t.
\begin{equation}
  \Lc f\;:=\;\lim_{t\to0}\frac{\mathcal{K}^t f-f}{t},
  \label{eq:koopman-gen-auto}
\end{equation}
defined for every $f$ for which the limit exists pointwise.  For $f\in C^1$ the
chain rule gives $\Lc f=\nabla f\cdot F$, the Lie derivative of $f$ along $F$.
An eigenpair $\Lc\phi=\lambda\phi$ evolves in closed form,
$\mathcal{K}^t\phi=e^{\lambda t}\phi$.

\paragraph{Time-varying systems.}
The flow matching ODE \eqref{eq:fm-ode-main} is non-autonomous, so the
construction above does not apply directly: the state reached after a duration
$\tau$ depends on the start time as well as on the state at that time.  As in
Section~\ref{sec:background}, we treat time as a state and work with the
autonomous system \eqref{eqn:dynamics_extended} on $\R^d\times\R$, i.e.,
$n=d+1$ and $F(x,s)=(u_s(x),1)$.  Its flow is given by the two-time flow map,
\begin{equation}
  \xi^{\tau}_{\text{ext}}(x,s)\;=\;\bigl(X_{s,s+\tau}(x),\,s+\tau\bigr),
  \label{eq:embedding-id}
\end{equation}
and the group property of $\xi_{\text{ext}}$ is the semigroup identity of
the flow map,
\begin{equation}
  X_{u,t}\circ X_{s,u}\;=\;X_{s,t},\qquad X_{s,s}=\text{id}.
  \label{eq:flow-semigroup}
\end{equation}
Specializing \eqref{eq:koopman-auto}--\eqref{eq:koopman-gen-auto} to
$\xi_{\text{ext}}$ gives the extended Koopman operators
$\mathcal{K}^{\tau}_{\text{ext}}f=f\circ\xi^{\tau}_{\text{ext}}$ and the extended generator
$\Lc_{\text{ext}}f=\partial_s f+\nabla_x f\cdot u_s$.  An eigenpair $\Lc_{\text{ext}}\phi=\lambda\phi$
therefore satisfies
\begin{equation}
  \phi\bigl(X_{s,s+\tau}(x),\,s+\tau\bigr)\;=\;e^{\lambda\tau}\,\phi(x,s),
  \label{eq:eig-evolution}
\end{equation}
which is the identity behind the KFM \eqref{eq:kfm-def}.  Every
Koopman construction for autonomous dynamics (invariant subspaces,
eigenfunctions, mode decompositions) thus transfers to the time-varying flow
once one works with $\Lc_{\text{ext}}$ on the extended state $(x,s)$.

\subsection{Building finite-dimensional Koopman approximations}
\label{app:acc-exp}

Throughout this subsection and the next, we consider the time varying dynamical system $\dot{x} = u_t(x)$ as in \eqref{eq:fm-ode-main}, and characterize the requirements that a finite-dimensional Koopman representation of \eqref{eq:fm-ode-main} needs. 
We assume $u_s(x)$ is $C^1$ in $(x,s)$ and its flow is defined for all times.
Then $(s,t,x)\mapsto X_{s,t}(x)$ is $C^1$ and satisfies
\eqref{eq:flow-semigroup}, $\mathcal{K}^{\tau}_{\text{ext}}$ is defined for
every $\tau\in\R$ with
$\mathcal{K}^{\sigma}_{\text{ext}}\mathcal{K}^{\tau}_{\text{ext}}=\mathcal{K}^{\sigma+\tau}_{\text{ext}}$,
and $\mathcal{K}^{\tau}_{\text{ext}}$ maps $C^1$ observables to $C^1$
observables.

\paragraph{Balancing accuracy and expressivity.}
We will focus on approximating the Koopman generator $\mathcal{L}_{\text{ext}}$. This is commonly done by finding a finite-dimensional subspace $\cW \subset \cF$ and defining $\cL^{\text{approx}} := \mathcal{P}_{\cW} \cL$. In Section \ref{sec:koopman-param}, we show that if $\cW$ is $\cL_{\text{ext}}$ invariant and contains the state velocity, then we can obtain a closed form expression for the flow map $X^{\operatorname{KFM}}_{s,t}$ of \eqref{eq:fm-ode-main}. In this section, we will provide some examples to clarify the meaning of both these requirements and show that they can conflict. 

\begin{figure}[ht]
  \centering
  \resizebox{0.95\textwidth}{!}{
\definecolor{aePlaneFill}{HTML}{DDF0D3}
\definecolor{aePlaneEdge}{RGB}{30,110,40}
\definecolor{aeBlue}{HTML}{1F5F7A}
\definecolor{aeOrange}{HTML}{E06A2C}
\definecolor{aePurple}{HTML}{9B2D9B}
\definecolor{aeGray}{HTML}{6E6E6E}
\begin{tikzpicture}[
    >={Stealth[length=2.4mm,width=1.7mm]},
    plane/.style={fill=aePlaneFill, draw=aePlaneEdge, line width=0.8pt},
    vec/.style={->, line width=1.1pt},
    proj/.style={->, dashed, aeGray, line width=0.8pt},
    err/.style={densely dotted, line width=0.8pt, black},
    lab/.style={font=\small},
    head/.style={font=\bfseries\normalsize, anchor=south west, inner sep=0pt},
    sub/.style={font=\footnotesize, anchor=north west, inner sep=0pt, text width=4.6cm},
  ]
  \newcommand{\aePlane}{%
    \draw[plane] (0,0) -- (3.4,0) -- (4.3,1.3) -- (0.9,1.3) -- cycle;
    \node[aePlaneEdge, font=\normalsize] at (4.25,0.3) {$\mathcal{W}$};}

  \begin{scope}[shift={(0,0)}]
    \node[head] at (0,3.55) {Accuracy};
    \node[sub]  at (0,3.45) {$\mathcal{L}_{\mathrm{ext}}$ maps $\mathcal{W}$ (almost) into itself};
    \aePlane
    \coordinate (O) at (0.8,0.4);
    \coordinate (Lf) at (3.3,2.35);
    \coordinate (PLf) at (3.3,0.95);
    \draw[proj] (O) -- (PLf);
    \draw[err] (Lf) -- (PLf);
    \node[lab, anchor=west] at ($(Lf)!0.5!(PLf)$) {error};
    \draw[vec, aeOrange] (O) -- (Lf);
    \draw[vec, aeBlue] (O) -- (1.3,1.12);
    \draw[line width=0.6pt] ($(O)+(12.4:0.95)$) arc (12.4:38.0:0.95);
    \node[lab] at ($(O)+(25:1.17)$) {$\theta$};
    \node[lab, aeBlue, anchor=south east] at (1.3,1.08) {$f$};
    \node[lab, aeOrange, anchor=south] at (Lf) {$\mathcal{L}_{\mathrm{ext}}f$};
    \node[lab, aeGray, anchor=north] at (2.3,0.62) {$P_{\mathcal{W}}\mathcal{L}_{\mathrm{ext}}f$};
    \node[anchor=north] at (2.15,-0.25)
      {$\displaystyle \delta(\mathcal{W}) = \sup_{\substack{f\in\mathcal{W}\\ \mathcal{L}_{\mathrm{ext}}f\neq 0}}
        \frac{\|\mathcal{L}_{\mathrm{ext}}f - P_{\mathcal{W}}\mathcal{L}_{\mathrm{ext}}f\|}{\|\mathcal{L}_{\mathrm{ext}}f\|}$};
  \end{scope}

  \begin{scope}[shift={(6.0,0)}]
    \node[head] at (0,3.55) {Expressivity};
    \node[sub]  at (0,3.45) {the velocity field is captured by $\mathcal{W}$};
    \aePlane
    \coordinate (O) at (0.8,0.4);
    \coordinate (V) at (3.3,2.25);
    \coordinate (PV) at (3.3,0.9);
    \draw[proj] (O) -- (PV);
    \draw[err] (V) -- (PV);
    \node[lab, anchor=west] at ($(V)!0.5!(PV)$) {error};
    \draw[vec, aePurple] (O) -- (V);
    \node[lab, aePurple, anchor=south] at (V) {$u_j$};
    \node[lab, aeGray, anchor=north] at (2.3,0.7) {$P_{\mathcal{W}}u_j$};
    \node[anchor=north] at (2.15,-0.25)
      {$\displaystyle \varepsilon_{u}(\mathcal{W}) = \max_{j}
        \frac{\|u_j - P_{\mathcal{W}}u_j\|}{\|u_j\|}$};
  \end{scope}

  \begin{scope}[shift={(12.0,0)}]
    \node[head] at (0,3.55) {Propagation};
    \node[sub]  at (0,3.45) {project, then evolve inside $\mathcal{W}$};
    \aePlane
    \coordinate (G) at (0.95,2.3);
    \coordinate (PG) at (0.95,0.45);
    \draw[dashed, aeGray, line width=0.8pt, ->] (G) -- (PG);
    \node[lab, aeGray, anchor=east] at (0.95,1.35) {$P_{\mathcal{W}}$};
    \draw[vec, aeOrange] (PG) .. controls (1.8,1.35) and (2.75,1.75) .. (3.65,2.15);
    \draw[vec, aeBlue] (PG) .. controls (1.8,1.05) and (2.6,0.25) .. (3.65,0.85);
    \draw[err] (3.65,2.15) -- (3.65,0.85);
    \fill[aePurple] (G) circle (1.6pt);
    \node[lab, aePurple, anchor=south] at (G) {$g$};
    \fill[black] (PG) circle (1.3pt);
    \node[lab, anchor=north east, inner sep=1pt] at (PG) {$P_{\mathcal{W}}g$};
    \node[lab, aeOrange, anchor=south west, inner sep=1pt] at (3.65,2.15) {$\mathcal{K}^{\sigma}_{\mathrm{ext}}P_{\mathcal{W}}g$};
    \node[lab, aeBlue, anchor=north, inner sep=2pt] at (3.3,0.62) {$\hat g(\sigma)$};
    \node[anchor=north] at (2.15,-0.25)
      {$\displaystyle \hat g(\sigma) = e^{\sigma\,P_{\mathcal{W}}\mathcal{L}_{\mathrm{ext}}P_{\mathcal{W}}}\,P_{\mathcal{W}}g$};
  \end{scope}
\end{tikzpicture}}
  \caption{Accuracy (left), expressivity (middle), and propagation of a
    projected observable within $\cW$ (right).}
  \label{fig:acc-exp-schematic}
\end{figure}
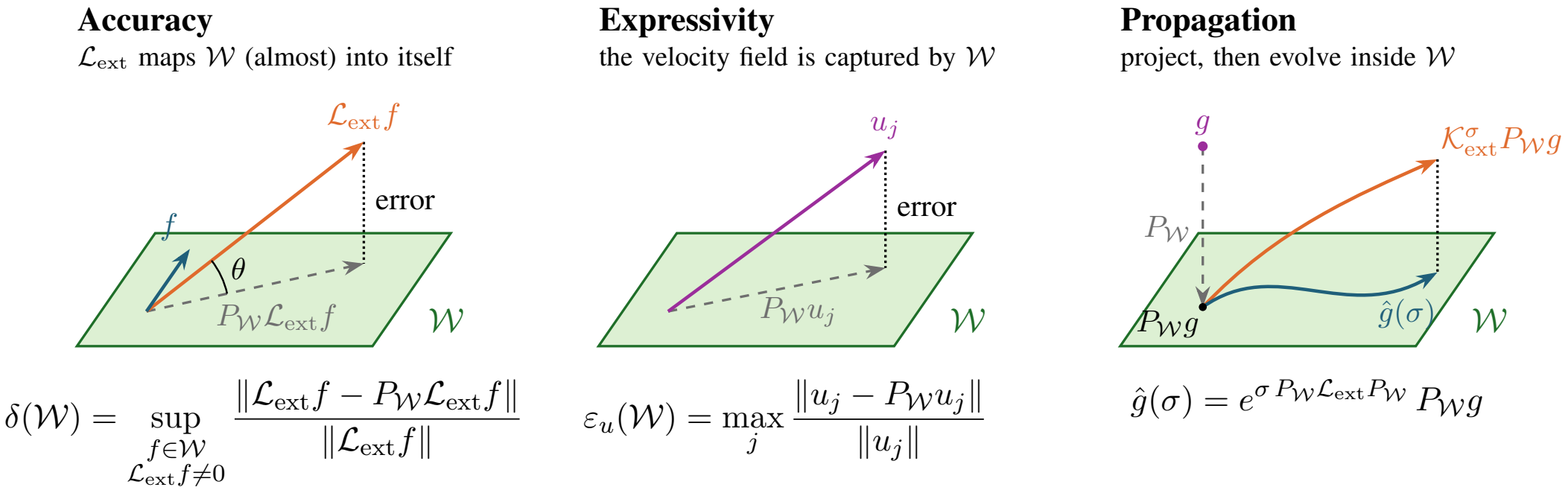

\paragraph{Example 1 (accurate and expressive).}
Consider the slow-manifold system~\citep{SB-BB-JP-JK:16}
$\dot x_1=\mu x_1$, $\dot x_2=\lambda(x_2-x_1^2)$ with $\lambda\neq2\mu$.
The observables
\[
  \phi_1=x_1,\qquad \phi_2=x_2-b\,x_1^2,\qquad \phi_3=x_1^2,
  \qquad b=\frac{\lambda}{\lambda-2\mu},
\]
are eigenfunctions of $\Lc_{\text{ext}}$ with $\Lambda=\operatorname{diag}(\mu,\lambda,2\mu)$.
They do not depend on $s$, so $\partial_s\phi_k=0$.  For $\phi_2$, note that
$\nabla\phi_2\cdot u=\lambda x_2-(\lambda+2\mu b)x_1^2$, which equals
$\lambda\phi_2$ exactly when $b(\lambda-2\mu)=\lambda$. The velocity lies in
their span,
\[
  u(x)=M\Phi(x),\qquad
  M=\begin{bmatrix}\mu&0&0\\0&\lambda&\lambda(b-1)\end{bmatrix},
\]
so $\cW$ is accurate and expressive, and the KFM \eqref{eq:kfm-def} is the
exact flow map
\[
X_{s,t}(x)=\bigl(e^{\mu\tau}x_1,\ e^{\lambda\tau}x_2+b\,(e^{2\mu\tau}-e^{\lambda\tau})\,x_1^2\bigr).
\]

\paragraph{A system where the two requirements conflict.}
Examples 2 and 3 use the scalar system $\dot x=-x^2$ on $\cX=(0,\infty)$.  It
is autonomous, so $\Lc_{\text{ext}}f=-x^2f'(x)$ for observables $f(x)$ that
do not depend on $s$.  Its flow map is $X_{s,t}(x)=x/(1+\tau x)$ with
$\tau=t-s$, which is a rational function of $x$ but not a polynomial.

\paragraph{Example 2 (expressive but not accurate).}
Take the polynomial spaces
$\mathcal{P}_p=\operatorname{span}\{1,x,\dots,x^p\}$ with $p\ge2$.  They
contain the velocity $u=-x^2$, so they are expressive.  The generator,
however, raises the degree of every monomial by one,
\[
  \Lc_{\text{ext}}x^k=-x^2\cdot kx^{k-1}=-k\,x^{k+1},
\]
so $\Lc_{\text{ext}}x^p\notin\mathcal{P}_p$ and no $\mathcal{P}_p$ is
accurate.  The flow map shows why.  Its Taylor series in $\tau$,
\[
  X_{s,t}(x)=x-\tau x^2+\tau^2x^3-\tau^3x^4+\cdots,
\]
contains every power of $x$, and each additional order in $\tau$ needs one more
monomial.  A polynomial space captures the velocity, which is the first-order
term, but the dynamics push the observables out of it.

\paragraph{Example 3 (accurate but not expressive).}
The observable $1/x$ evolves linearly in time, since
$\Lc_{\text{ext}}(1/x)=-x^2\cdot(-1/x^2)=1$, i.e., $1/X_{s,t}(x)=1/x+\tau$.
Exponentials of this clock coordinate are therefore eigenfunctions,
\[
  \phi_\lambda(x)=e^{\lambda/x},\qquad
  \Lc_{\text{ext}}\phi_\lambda=-x^2\cdot\Bigl(-\frac{\lambda}{x^2}\Bigr)e^{\lambda/x}=\lambda\,\phi_\lambda.
\]
For distinct $\lambda_1,\dots,\lambda_m$, the space
$\mathcal{E}_m=\operatorname{span}\{e^{\lambda_k/x}\}_{k=1}^m$ is invariant,
with $\Lambda=\operatorname{diag}(\lambda_k)$, so it is accurate.  It is not
expressive.  Every element of $\mathcal{E}_m$ stays bounded as $x\to\infty$,
while $u=-x^2$ does not, so $u\notin\mathcal{E}_m$ on $(0,\infty)$.  Both $u$
and the elements of $\mathcal{E}_m$ are analytic on $(0,\infty)$, so if
$u$ agreed with an element of $\mathcal{E}_m$ on some interval, it would agree
everywhere.  Hence $u\notin\mathcal{E}_m$ even on a bounded interval such as
the one used in the numerics below.

\paragraph{No subspace is both.}
For this system the conflict cannot be resolved: no finite-dimensional $\cW$ is
both accurate and expressive.  If it were, invariance would give
$\mathcal{K}^{\sigma}_{\text{ext}}u\in\cW$ for every $\sigma\ge0$.  But
$\mathcal{K}^{\sigma}_{\text{ext}}u=-x^2/(1+\sigma x)^2$, and these rational
functions have double poles at the distinct points $-1/\sigma$.  They are
therefore linearly independent and cannot all lie in a finite-dimensional
space.

\begin{figure}[ht]
  \centering
  \includegraphics[width=\textwidth]{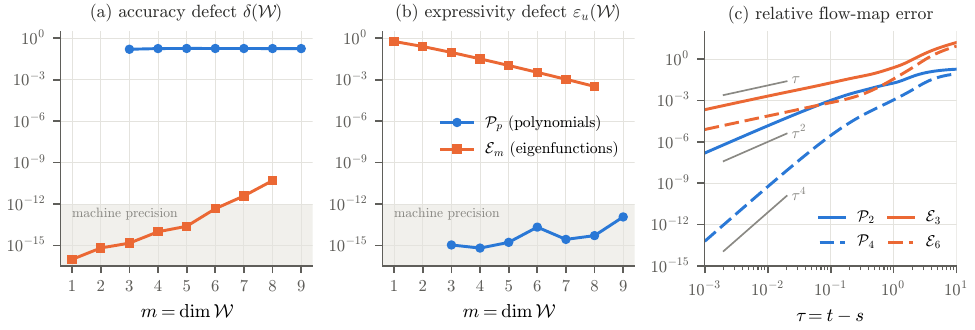}
  \caption{$\dot x=-x^2$ with polynomial spaces $\mathcal{P}_p$ (expressive)
    and eigenfunction spaces $\mathcal{E}_m$ (accurate). (a)--(b) The two
    metrics \eqref{eq:acc-exp-metrics} versus $m=\dim\cW$. (c) Relative
    flow map error $\|\hat X_{0,\tau}-X_{0,\tau}\|/\|x\|$ in $L^2(\mu)$.  Grey
    lines mark slopes $\tau$, $\tau^2$ and $\tau^4$.}
  \label{fig:acc-exp-numerics}
\end{figure}

\paragraph{Numerics.}
We compare $\mathcal{P}_p$ and $\mathcal{E}_m$, with $\lambda_k=-(k-1)$, in
$L^2(\mu)$ for $\mu$ uniform on $[\tfrac12,3]$, with $P_{\cW}$ the orthogonal
projection onto $\cW=\operatorname{span}\Phi$.  Two scalar metrics measure the
two requirements,
\begin{equation}
  \delta(\cW):=\sin\theta_{\max}\bigl(\cW,\Lc_{\text{ext}}\cW\bigr),
  \qquad
  \varepsilon_u(\cW):=\frac{\|u-P_{\cW}u\|}{\|u\|}.
  \label{eq:acc-exp-metrics}
\end{equation}
The {accuracy metric} $\delta$ is the sine of the largest principal angle
between $\cW$ and its image under the generator, and it vanishes exactly when
$\cW$ is invariant.  The {expressivity metric} $\varepsilon_u$ is the
relative error of the best approximation of the velocity in $\cW$, and it
vanishes exactly when $\cW$ contains the velocity.  To predict the flow map, we
fit $P_{\cW}\Lc_{\text{ext}}\Phi=A_{\cW}\Phi$ and $P_{\cW}u=M\Phi$ by EDMD
for the generator~\citep{SK-FN-SP-JHN-CC-CS:20} and integrate,
\begin{equation}
  \hat X_{s,t}(x)=x+M\Bigl(\int_0^{\tau}e^{\sigma A_{\cW}}\,d\sigma\Bigr)\Phi(x,s),
  \qquad \tau=t-s.
  \label{eq:acc-exp-model}
\end{equation}
With an eigenbasis, $A_{\cW}=\Lambda$ and \eqref{eq:acc-exp-model} is the KFM
\eqref{eq:kfm-def}.  Figure~\ref{fig:acc-exp-numerics} shows the results.
\begin{itemize}
  \item {metrics.} Each family is exact in one metric and bounded away from
    zero in the other. $\delta(\mathcal{P}_p)\approx0.17$ for every $p$, while
    $\varepsilon_u(\mathcal{E}_m)$ decays geometrically but never vanishes, as
    the impossibility argument above requires.
  \item {Prediction.} The error of \eqref{eq:acc-exp-model} grows like
    $\tau$ whenever $\varepsilon_u>0$, because the velocity residual is
    integrated. An accuracy metric alone enters only at order $\tau^p$ for
    $\mathcal{P}_p$, because $\Lc_{\text{ext}}^ku\in\mathcal{P}_p$ for
    $k\le p-2$.
  \item {Example 1.} Both metrics are below $2\times10^{-15}$, and
    \eqref{eq:acc-exp-model} matches the exact flow to $10^{-13}$ for
    $\tau\in[0,30]$.
\end{itemize}

\paragraph{Invariance under the operators and under the generator.}
We have used invariance under $\Lc_{\text{ext}}$ and under
$\{\mathcal{K}^{\sigma}_{\text{ext}}\}_{\sigma\in\R}$ interchangeably.  For
finite-dimensional subspaces of $C^1$ observables the two notions coincide.
The key identity is the chain rule along trajectories: since
$\partial_\sigma X_{s,s+\sigma}(x)=u_{s+\sigma}\bigl(X_{s,s+\sigma}(x)\bigr)$,
every $C^1$ observable $f$ satisfies
\begin{equation}
  \frac{d}{d\sigma}\bigl(\mathcal{K}^{\sigma}_{\text{ext}}f\bigr)(x,s)
  =\bigl(\partial_s f+\nabla_x f\cdot u_s\bigr)\bigl(X_{s,s+\sigma}(x),s+\sigma\bigr)
  =\bigl(\mathcal{K}^{\sigma}_{\text{ext}}\Lc_{\text{ext}}f\bigr)(x,s).
  \label{eq:koopman-chain-rule}
\end{equation}

\begin{lemma}[Finite-dimensional invariant subspaces]
\label{lem:op-gen-invariance}
Let $\cW$ be an $m$-dimensional space of $C^1$ observables
$f:\R^d\times\R\to\C$ with basis $\Phi=(\phi_1,\dots,\phi_m)^\top$.  The
following are equivalent.
\begin{enumerate}
  \item[\textup{(i)}] $\mathcal{K}^{\sigma}_{\text{ext}}\cW\subseteq\cW$ for all $\sigma\ge0$.
  \item[\textup{(ii)}] $\Lc_{\text{ext}}\cW\subseteq\cW$.
\end{enumerate}
In that case there is $A_{\cW}\in\C^{m\times m}$ with
$\Lc_{\text{ext}}\Phi=A_{\cW}\Phi$ and
$\mathcal{K}^{\sigma}_{\text{ext}}\Phi=e^{\sigma A_{\cW}}\Phi$ for all
$\sigma\in\R$.
\end{lemma}
\begin{proof}
  (ii)$\Rightarrow$(i).  Write $\Lc_{\text{ext}}\Phi=A_{\cW}\Phi$ and
  fix $(x,s)$.  By \eqref{eq:koopman-chain-rule} and linearity,
  $g(\sigma):=(\mathcal{K}^{\sigma}_{\text{ext}}\Phi)(x,s)$ solves
  $g'(\sigma)=(\mathcal{K}^{\sigma}_{\text{ext}}A_{\cW}\Phi)(x,s)=A_{\cW}\,g(\sigma)$
  with $g(0)=\Phi(x,s)$.  Hence
  $g(\sigma)=e^{\sigma A_{\cW}}\Phi(x,s)$ for all $\sigma\in\R$, i.e.,
  $\mathcal{K}^{\sigma}_{\text{ext}}\Phi=e^{\sigma A_{\cW}}\Phi$, and
  $\mathcal{K}^{\sigma}_{\text{ext}}\cW\subseteq\cW$.

  (i)$\Rightarrow$(ii).  Since $\Phi$ is a basis,
  $\mathcal{K}^{\sigma}_{\text{ext}}\Phi=G(\sigma)\Phi$ for a unique
  $G(\sigma)\in\C^{m\times m}$, with $G(0)=I_m$. Differentiating
  $\mathcal{K}^{\sigma}_{\text{ext}}\Phi=G(\sigma)\Phi$ at $\sigma=0$
  gives $\Lc_{\text{ext}}\Phi=G'(0)\Phi\in\cW$ by
  \eqref{eq:koopman-chain-rule}.  The final claim follows from
  (ii)$\Rightarrow$(i) with $A_{\cW}:=G'(0)$.
\end{proof}

The result uses finite dimensionality in an essential way.  For closed
infinite-dimensional subspaces, invariance under the semigroup still
implies invariance under the generator (on its domain), but the
converse fails~\citep{KJE-RN:00}.

\subsection{Time--state separability and finite-dimensional Koopman
  representations}\label{app:tss-proof}

This section makes Theorem~\ref{th:tss-equivalence-main} precise and proves
it, under the assumptions of Appendix~\ref{app:acc-exp}. We begin by
defining Koopman orbits which allow us to connect TSS flow maps and
finite Koopman representations.

\paragraph{Koopman orbits.}
For a continuous vector-valued observable $g=(g_1,\dots,g_d)$, acted on
componentwise, define its {Koopman orbit}
\begin{equation}
  \mathcal{O}(g)\;:=\;\operatorname{span}\bigl\{\mathcal{K}^{\tau}_{\text{ext}}g_i\;:\;i=1,\dots,d,\ \tau\in\R\bigr\}.
  \label{eq:orbit}
\end{equation}
Two facts make the orbit the natural object.  It is invariant, because
$\mathcal{K}^{\sigma}_{\text{ext}}\mathcal{K}^{\tau}_{\text{ext}}g_i=\mathcal{K}^{\sigma+\tau}_{\text{ext}}g_i$.
It is also the smallest invariant space containing $g$, because any invariant
$\cW$ with $g_i\in\cW$ contains every $\mathcal{K}^{\tau}_{\text{ext}}g_i$.
Hence $g$ lies in some finite-dimensional Koopman representation if and only
if $\dim\mathcal{O}(g)<\infty$, and $\mathcal{O}(g)$ is then the smallest one.

\begin{lemma}[The TSS rank is the dimension of the state orbit]
\label{thm:tss-formal}
The flow map $X$ is TSS of rank $r$ if and only if $\dim\mathcal{O}(x)\le r$.
\end{lemma}

\begin{proof}
The orbit of the state has a direct physical meaning.  Since
$(\mathcal{K}^{\tau}_{\text{ext}}x_i)(x,s)=e_i^\top X_{s,s+\tau}(x)$,
\begin{equation}
  \mathcal{O}(x)\;=\;\operatorname{span}\bigl\{(x,s)\mapsto c^\top X_{s,s+\tau}(x)\;:\;c\in\C^d,\ \tau\in\R\bigr\}.
  \label{eq:tss-W}
\end{equation}
($\Rightarrow$) If $X_{s,t}(x)=A(t-s)B(x,s)$, then for every $i$ and $\tau$, the basis function of $\mathcal{O}(x)$ satisfies
\[
  \bigl(\mathcal{K}^{\tau}_{\text{ext}}x_i\bigr)(x,s)=e_i^\top A(\tau)B(x,s)
  =\bigl(A(\tau)^\top e_i\bigr)^\top B(x,s),
\]
and hence $\mathcal{O}(x) \subseteq \operatorname{span}\{B_1,\dots,B_r\} \implies \dim\mathcal{O}(x)\le r$.  

\noindent
($\Leftarrow$)  Let $m:=\dim\mathcal{O}(x)\le r$ and let $\Phi$ be a basis of
$\mathcal{O}(x)$.  Since each $\mathcal{K}^{\tau}_{\text{ext}}x_i$ lies in
$\mathcal{O}(x)$, there is a unique $C(\tau)\in\C^{d\times m}$ with
$\mathcal{K}^{\tau}_{\text{ext}}x=C(\tau)\Phi$.  Evaluating at $(x,s)$ gives
\begin{equation}
  (\mathcal{K}^{\tau}_{\text{ext}}x) (x,s) = X_{s,s+\tau}(x)\;=\;C(\tau)\,\Phi(x,s),
  \label{eq:tss-proof-3}
\end{equation}
which is TSS of rank $m$.  
\end{proof}
\medskip
\noindent\textbf{Theorem~\ref{th:tss-equivalence-main} (TSS flow maps and Koopman representations containing the velocity).}
{If $X_{s,t}$ is TSS of rank $r$ and a flow map of \eqref{eq:fm-ode-main}, then $\mathcal{O}(x)$ is a finite-dimensional
Koopman representation of dimension at most $r$ that is invariant under
$\Lc_{\text{ext}}$ and contains the velocity.  Conversely, if $\cW$ is a
finite-dimensional Koopman invariant subspace of dimension $m$ that contains the
velocity, then its corresponding flow map $X_{s,t}$ is TSS of rank at most $d+m$.}

\begin{proof}
($\Rightarrow$)  By Lemma~\ref{thm:tss-formal}, $\dim\mathcal{O}(x)\le r$.
Since $\mathcal{O}(x)$ is finite-dimensional and invariant under
$\mathcal{K}^{\sigma}_{\text{ext}}$, Lemma~\ref{lem:op-gen-invariance} says that $\mathcal{O}(x)$ is also invariant under the Koopman generator i.e.,
$\Lc_{\text{ext}}\mathcal{O}(x)\subseteq\mathcal{O}(x)$.  Since
$x_i\in\mathcal{O}(x)$ and $\Lc_{\text{ext}}x_i=\partial_s x_i+\nabla_x x_i\cdot u_s=e_i^\top u_s$,
every velocity component lies in $\mathcal{O}(x)$.

($\Leftarrow$)  Let $\Phi$ be a basis of $\cW$ and write $u=M\Phi$.  By
Lemma~\ref{lem:op-gen-invariance},
$\mathcal{K}^{\sigma}_{\text{ext}}\Phi=e^{\sigma A_{\cW}}\Phi$ for some
$A_{\cW}\in\C^{m\times m}$.  Integrating the ODE along the trajectory,
\[
  X_{s,s+\tau}(x)=x+\int_0^{\tau}\bigl(\mathcal{K}^{\sigma}_{\text{ext}}u\bigr)(x,s)\,d\sigma
  =x+M\Bigl(\int_0^{\tau}e^{\sigma A_{\cW}}\,d\sigma\Bigr)\Phi(x,s),
\]
which is TSS with $A(\tau)=\bigl[\,I_d\mid M\!\int_0^{\tau}e^{\sigma A_{\cW}}d\sigma\,\bigr]$
and $B(x,s)=\bigl[\,x;\,\Phi(x,s)\,\bigr]$, of rank $\leq d+m$.
\end{proof}

\subsection{Proof of the flow map in a Koopman eigenbasis}
\label{app:koopman-flow-map-proof}
\begin{proof}[Proof of Lemma~\ref{lem:koopman-flow-map}]
Along a trajectory each eigenfunction evolves as
$\phi_k(X_{s,s+\sigma}(x),s+\sigma)=e^{\lambda_k\sigma}\phi_k(x,s)$.
Integrating $u_s(x)=M\,\Phi(x,s)$ from $s$ to $t$ gives the flow map:
\begin{align*}
  X_{s,t}(x)&\;=\;x+\int_0^{\tau}M\,\Phi\bigl(X_{s,s+\sigma}(x),s+\sigma\bigr)\,d\sigma
  \;=\;x+M\Bigl(\int_0^{\tau}e^{\Lambda\sigma}d\sigma\Bigr)\Phi(x,s),\\
  &\;=\;x+M\,\Psi(\Lambda,\tau)\,\Phi(x,s),\qquad \tau:=t-s.
\end{align*}
Here, $u_s(x)=M\,\Phi(x,s)$ is the {Koopman mode decomposition} of the velocity field.
\end{proof}

\subsection{Proof of the self-consistency theorem}
\label{sec:self-consistency-invariance-proximity}

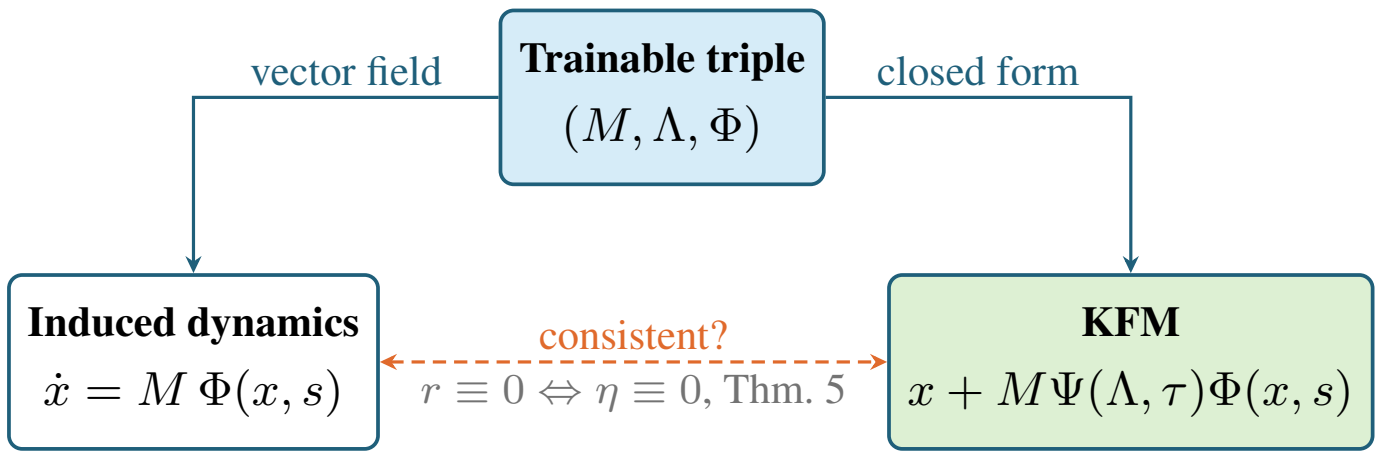
\begin{figure}[t]
  \centering
  \begin{minipage}[c]{0.65\linewidth}
  \centering
  \begin{tikzpicture}[
      box/.style={draw=kfmline, line width=0.7pt, rounded corners=2.5pt,
                  fill=kfmblue, align=center, minimum width=21mm,
                  minimum height=11.5mm, inner xsep=3.5pt, font=\footnotesize},
      arr/.style={-{Stealth[length=3.2pt,width=3pt]}, line width=0.6pt, draw=kfmline},
      biarr/.style={arr, {Stealth[length=3.2pt,width=3pt]}-{Stealth[length=3.2pt,width=3pt]}},
      toplab/.style={font=\scriptsize, text=kfmline, above=2pt, inner sep=0pt},
      botlab/.style={font=\scriptsize, text=black!55, below=2pt, inner sep=0pt}]
    \node[box] (tri) at (0,0)
          {{\scriptsize\bfseries Trainable triple}\\[2pt] $(M,\Lambda,\Phi)$};
    \node[box, fill=white] (dyn) at (-3.1,-1.75)
          {{\scriptsize\bfseries Induced dynamics}\\[2pt] $\dot x=M\,\Phi(x,s)$};
    \node[box, fill=kfmgreen] (kfm) at (3.1,-1.75)
          {{\scriptsize\bfseries KFM}\\[2pt] $x+M\Psi(\Lambda,\tau)\Phi(x,s)$};
    \draw[arr] (tri.west) -| node[toplab, pos=0.25] {vector field} (dyn.north);
    \draw[arr] (tri.east) -| node[toplab, pos=0.25] {closed form} (kfm.north);
    \draw[biarr, draw=kfmorange, dash pattern=on 2.5pt off 1.5pt] (dyn) --
          node[toplab, text=kfmorange] {consistent?}
          node[botlab] {$r\equiv0\Leftrightarrow\eta\equiv0$,
                        Thm.~\ref*{prop:self-consistency}} (kfm);
  \end{tikzpicture}
  \end{minipage}\hfill
  \begin{minipage}[c]{0.32\linewidth}
  \caption{\textbf{Self-consistency.} A triple $(M,\Lambda,\Phi)$ defines
  an induced dynamics and a KFM map. $\eta$ and $r$ measure whether they agree.}
  \label{fig:self-consistency}
  \end{minipage}
\end{figure}

We restate Theorem~\ref{prop:self-consistency} and prove it. Throughout, $(M,\Lambda,\Phi)$ is a candidate triple with induced dynamics and generator \eqref{eq:candidate-system}, induced flow $X^{\text{triple}}$, candidate KFM $X^{\operatorname{KFM}}$ \eqref{eq:kfm-def}, and metrics $\eta$, $r$ as in Definition~\ref{def:metrics-main}.

\medskip
\noindent\textbf{Theorem~\ref{prop:self-consistency} (Self-consistency).}
{Let $(M,\Lambda,\Phi)$ be a $C^1$ candidate triple. Consider
(i)~$\eta\equiv0$, (ii)~$r\equiv0$, i.e., $\Lc_{\text{ext}}\phi_k=\lambda_k\phi_k$ for all $k$, and
(iii)~$X^{\operatorname{KFM}}_{s,t}=X^{\text{triple}}_{s,t}$.
Then (i)$\Leftrightarrow$(ii)$\Rightarrow$(iii). If $M$ has full column rank, then (iii)$\Rightarrow$(i).}

\begin{proof}
Fix $(x,s)$ and write $Y_\tau:=X^{\operatorname{KFM}}_{s,s+\tau}(x)$, so that $\partial_\tau Y_\tau=Me^{\Lambda\tau}\Phi(x,s)$ by \eqref{eq:kfm-def}. Differentiating $\eta(s,s+\tau;x)$ in $\tau$ and substituting $e^{\Lambda\tau}\Phi(x,s)=\Phi(Y_\tau,s+\tau)+\eta(s,s+\tau;x)$ gives
\begin{equation}
  \label{eq:sc-eta-ode}
  \partial_\tau\eta(s,s+\tau;x)=-r(Y_\tau,s+\tau)+\bigl(\Lambda-\nabla_x\Phi(Y_\tau,s+\tau)\,M\bigr)\,\eta(s,s+\tau;x).
\end{equation}
Hence, if $\eta\equiv0$, then the LHS of \eqref{eq:sc-eta-ode} vanishes $\implies r(Y_\tau,s+\tau)=0$ for all $\tau \geq 0$. Plugging in $\tau=0$ this is $r(x,s)=0$. Thus, {(i)$\Rightarrow$(ii)}. Conversely, if $r\equiv0$, then \eqref{eq:sc-eta-ode} is a linear ODE in $\tau$ with continuous coefficients and initial value $\eta(s,s;x)=0$, so $\eta\equiv0$ by uniqueness. This proves {(ii)$\Rightarrow$(i)}. If $\eta\equiv0$, then $\partial_\tau Y_\tau=Me^{\Lambda\tau}\Phi(x,s)=M\Phi(Y_\tau,s+\tau)$ with $Y_0=x$. So $Y_\tau$ solves the induced dynamics \eqref{eq:candidate-system}, and uniqueness of its solutions gives $X^{\operatorname{KFM}}_{s,t}=X^{\text{triple}}_{s,t}$. Thus, {(i)$\Rightarrow$(iii)}. Finally, differentiating both sides of $X^{\operatorname{KFM}}_{s,t}=X^{\text{triple}}_{s,t}$ in $t$ gives $Me^{\Lambda\tau}\Phi(x,s)=M\Phi(X^{\operatorname{KFM}}_{s,t}(x),t)$, i.e., $M\eta(s,t;x)=0$. If $M$ has full column rank, then $\eta(s,t;x)=0$ and {(iii)$\Rightarrow$(i)}.
\end{proof}

\subsection{Proof of the residual identities}
\label{sec:connections-lsd-esd}

We restate Proposition~\ref{prop:residuals} and prove it. Throughout, $X_{s,t}:=X^{\operatorname{KFM}}_{s,t}$ is the KFM \eqref{eq:kfm-def} of a $C^1$ candidate triple $(M,\Lambda,\Phi)$ with $\tau:=t-s$, its diagonal velocity is $v_{s,s}=M\Phi(\cdot,s)$, and $\eta$, $r$ are the metrics of Definition~\ref{def:metrics-main}.

\medskip
\noindent\textbf{Proposition~\ref{prop:residuals} (Residual identities).}
{Under the KFM parametrization \eqref{eq:kfm-def}, the residuals \eqref{eq:residuals-main} satisfy
$R^{L}_{s,t}(x)=M\,\eta(s,t;x)$, $R^{E}_{s,t}(x)=M\,\Psi(\Lambda,t-s)\,r(x,s)$, and $R^{P}_{s,u,t}(x)=M\,\Psi(\Lambda,t-u)\,\eta(s,u;x)$ for $u\in[s,t]$.}

\begin{proof}
From \eqref{eq:kfm-def}, $\partial_\tau\Psi(\Lambda,\tau)=e^{\Lambda\tau}$ and $\Lambda\Psi(\Lambda,\tau)=e^{\Lambda\tau}-I$. Differentiating \eqref{eq:kfm-def} in the end time gives $\partial_tX_{s,t}(x)=Me^{\Lambda\tau}\Phi(x,s)$, while $v_{t,t}(X_{s,t}(x))=M\Phi(X_{s,t}(x),t)$. Subtracting,
\[
  R^{L}_{s,t}(x)=M\bigl(e^{\Lambda\tau}\Phi(x,s)-\Phi(X_{s,t}(x),t)\bigr)=M\,\eta(s,t;x).
\]
Next, differentiating \eqref{eq:kfm-def} in the start time and in the state gives $\partial_sX_{s,t}(x)=-Me^{\Lambda\tau}\Phi(x,s)+M\Psi(\Lambda,\tau)\,\partial_s\Phi(x,s)$ and $\partial_xX_{s,t}(x)\cdot M\Phi(x,s)=M\Phi(x,s)+M\Psi(\Lambda,\tau)\,\nabla_x\Phi(x,s)\cdot M\Phi(x,s)$. Adding the two and using $I-e^{\Lambda\tau}=-\Lambda\Psi(\Lambda,\tau)$, with $\Lambda$ and $\Psi(\Lambda,\tau)$ commuting since both are diagonal,
\[
  R^{E}_{s,t}(x)=M\Psi(\Lambda,\tau)\bigl(\partial_s\Phi+\nabla_x\Phi\cdot M\Phi-\Lambda\Phi\bigr)(x,s)=M\,\Psi(\Lambda,\tau)\,r(x,s).
\]
Finally, fix $u\in[s,t]$ and let $y:=X_{s,u}(x)=x+M\Psi(\Lambda,u-s)\Phi(x,s)$. Splitting the integral in \eqref{eq:kfm-def} at $u-s$ gives $\Psi(\Lambda,t-s)-\Psi(\Lambda,u-s)=e^{\Lambda(u-s)}\Psi(\Lambda,t-u)$. Hence
\begin{align*}
  R^{P}_{s,u,t}(x)&=X_{s,t}(x)-y-M\Psi(\Lambda,t-u)\Phi(y,u)\\
  &=M\Psi(\Lambda,t-u)\bigl(e^{\Lambda(u-s)}\Phi(x,s)-\Phi(y,u)\bigr)\\
  &=M\,\Psi(\Lambda,t-u)\,\eta(s,u;x).
\end{align*}
Thus, all three residuals are projections of the self-consistency metrics.
\end{proof}

\subsection{Improved mean flow through the Koopman lens}
\label{sec:kimf}
By \eqref{eq:imf-esd}, the iMF residual \eqref{eq:imf_residual} (Appendix~\ref{sec:imf}) sees the network's derivatives only through the ESD residual $R^{E}_{s,t}$. Under the KFM parametrization \eqref{eq:kfm-def}, Proposition~\ref{prop:residuals} gives
\[
  R^{E}_{s,t}(x) = M\Psi(\Lambda,\tau)\,r(x,s),
\]
so the iMF residual becomes
\begin{equation}
\boxed{
  R^{\text{KiMF}}_{s,t}(x,x_1)\;=\;
  v^{\theta}_{s,t}(x) - u_s(x \mid x_1) - \,\sg\{v^{\theta}_{s,t}(x) - v^{\theta}_{s,s}(x) + M \Psi(\Lambda, \tau) r(x,s)\}  
  \label{eq:kimf}
}  
\end{equation}

Under the KFM,
$v^{\theta}_{s,t}-v^{\theta}_{s,s}=M\bigl(\Psi(\Lambda,\tau)/\tau-I_m\bigr)\Phi(x,s)$
is available in closed form, so the only derivative information inside
the stop-gradient is the infinitesimal metric $r(x,s)$, pushed through
$M\Psi(\Lambda,\tau)$ exactly as in ESD. Hence, \kiMF{} fits the
average velocity to the conditional velocity while penalizing the
self-consistency metric $r$, and when the triple is self-consistent
($r\equiv0$) the residual reduces in value to
$v^{\theta}_{s,s}(x)-u_s(x\mid x_1)$, i.e., conditional flow matching
on the diagonal velocity $M\Phi$.

\newpage

\section{Training and evaluation details}
\label{app:training-details}
We begin by describing the common implementation details shared by all algorithms. Then, Algorithms~\ref{alg:lsd}--\ref{alg:kimf} describe the training loops of each objective and its KFM variant. Next, we describe the specific settings for all cases in detail. Table~\ref{tab:hparams} summarizes all hyperparameters. All training is performed on a single NVIDIA A100-SXM4-80GB GPU.

In general, the probability paths can be built from a stochastic
interpolant \citep{MA-NB-EVE:25} $x_t=\alpha_tx_0+\beta_tx_1$, where
$x_0$ is Gaussian and $x_1\sim q_1$. The corresponding conditional
velocity is $u_t=\dot\alpha_tx_0+\dot\beta_tx_1$. Our experiments use
the linear interpolant $\alpha_t=1-t$, $\beta_t=t$, for which
$u_t=x_1-x_0$. 
Diagonal times are drawn as $t\sim\rho$, and off-diagonal pairs as
$(s,t)\sim\rho_{\text{od}}$. We test two time-sampling schemes. The first is
uniform: $\rho=\mathcal{U}[0,1]$, and off-diagonal pairs are drawn as
$s\sim\mathcal{U}[0,1]$ and then $t\sim\mathcal{U}[s,1]$. The second is
logit-normal: $\rho=p_{\text{ln}}(\mu,\sigma)$, the law of
$\operatorname{sigmoid}(\mu+\sigma z)$ with $z\sim\mathcal{N}(0,1)$
\citep{ZG-MD-XB-JK-KH:25}, and $(s,t)$ is the ordered pair of two independent
draws from $\rho$. In Table~\ref{tab:scratch}, LSD on CIFAR-10 uses logit-normal sampling, and
all other models use uniform sampling. Table~\ref{tab:diag-frac} ablates this choice and the effect of other hyperparameters.
Each batch of size $B$ is split into
$B_d=\lfloor f_{\text{diag}}B\rfloor$ diagonal examples ($t=s$) and
$B_o=B-B_d$ off-diagonal examples ($s<t$), where $f_{\text{diag}}$ is
the diagonal fraction. Each squared residual $\ell$ enters the loss
through a normalization $\mathcal{N}(\ell)$. The choice
$\mathcal{N}(\ell)=\ell$ recovers the plain squared loss, and our
experiments use the adaptive normalization of MeanFlow
\citep{ZG-MD-XB-JK-KH:25},
$\mathcal{N}(\ell)=\ell/(\sg(\ell)+10^{-3})^{0.75}$. The trainable
parameters form the triple $(M,\Lambda,\Phi)$. Its exponential moving
average (EMA) copy $(\bar M,\bar\Lambda,\bar\Phi)$ never receives
gradients and defines the kernel
$\bar\Psi(\tau):=\Psi(\bar\Lambda,\tau)$. With this notation, the
diagonal term is the same in all KFM algorithms:
\begin{equation}
  \Lc_{\text{diag}}=\frac{1}{B_d}\sum_{i=1}^{B_d}\mathcal{N}\bigl(\|M\Phi(x^i_{t_i},t_i)-u^i_{t_i}\|^2\bigr),\qquad t_i\sim\rho.
  \label{eq:diag-term}
\end{equation}

\begin{figure}[ht]
  \centering
  \scriptsize
  \begin{minipage}[t]{0.49\linewidth}
  \begin{algorithm2e}[H]
    \caption{LSD \citep{NB-MA-EVE:25}}
    \label{alg:lsd}
    \KwIn{data $q_1$; model $v^\theta_{s,t}$, EMA copy $\bar v_{s,t}$; time law $\rho$; normalization $\mathcal{N}$; $\alpha_t,\beta_t$ $B$; $f_\text{diag}$; $\lambda_{\text{diag}}$.}
    \Repeat{converged}{
      Sample $B_d=\lfloor f_{\text{diag}}B\rfloor$ pairs $(x_0^i,x_1^i)$ and times $t_i\sim\rho$\;
      $x^i_{t_i}=\alpha_{t_i}x_0^i+\beta_{t_i}x_1^i$, $u^i_{t_i}=\dot\alpha_{t_i}x_0^i+\dot\beta_{t_i}x_1^i$\;
      $\Lc_{\text{diag}}=\frac{1}{B_d}\sum_i\mathcal{N}\bigl(\|v^\theta_{t_i,t_i}(x^i_{t_i})-u^i_{t_i}\|^2\bigr)$\;
      Sample $B_o\!=\!B\!-\!B_d$ pairs $(x_0^j,x_1^j)$ and $(s_j,t_j)\sim\rho_{\text{od}}$\;
      $x^j_{s_j}=\alpha_{s_j}x_0^j+\beta_{s_j}x_1^j$, $\tau_j=t_j-s_j$\;
      Network: $v_j=v^\theta_{s_j,t_j}(x^j_{s_j})$\;
      Map: $X_j=x^j_{s_j}+\tau_j\,v_j$\;
      Derivative, one JVP in $t$: $\partial_tX_j$\;
      Teacher: $\hat b_j=\bar v_{t_j,t_j}(\sg\{X_j\})$\;
      Residual: $R_j=\partial_tX_j-\sg\{\hat b_j\}$\;
      $\Lc_{\text{off}}=\frac{1}{B_o}\sum_j\mathcal{N}\bigl(\|R_j\|^2\bigr)$\;
      Update with $\nabla(\lambda_{\text{diag}}\Lc_{\text{diag}}+\Lc_{\text{off}})$; update EMA\;
    }
    \KwOut{$X_{s,t}(x)=x+(t-s)\,\bar v_{s,t}(x)$.}
  \end{algorithm2e}
  \end{minipage}\hfill
  \begin{minipage}[t]{0.49\linewidth}
  \begin{algorithm2e}[H]
    \caption{\kLSD{} (ours)}
    \label{alg:klsd}
    \KwIn{data $q_1$; \kdiff{triple $(M,\Lambda,\Phi)$, EMA copy $(\bar M,\bar\Lambda,\bar\Phi)$}; time law $\rho$; normalization $\mathcal{N}$;$\alpha_t,\beta_t$;  $B$; $f_\text{diag}$; $\lambda_{\text{diag}}$.}
    \Repeat{converged}{
      Sample $B_d=\lfloor f_{\text{diag}}B\rfloor$ pairs $(x_0^i,x_1^i)$ and times $t_i\sim\rho$\;
      $x^i_{t_i}=\alpha_{t_i}x_0^i+\beta_{t_i}x_1^i$, $u^i_{t_i}=\dot\alpha_{t_i}x_0^i+\dot\beta_{t_i}x_1^i$\;
      $\Lc_{\text{diag}}=\frac{1}{B_d}\sum_i\mathcal{N}\bigl(\|\kdiff{M\Phi(x^i_{t_i},t_i)}-u^i_{t_i}\|^2\bigr)$\;
      Sample $B_o\!=\!B\!-\!B_d$ pairs $(x_0^j,x_1^j)$ and $(s_j,t_j)\sim\rho_{\text{od}}$\;
      $x^j_{s_j}=\alpha_{s_j}x_0^j+\beta_{s_j}x_1^j$, $\tau_j=t_j-s_j$\;
      \kdiff{Features: $a_j=\Phi(x^j_{s_j},s_j)$}\;
      Map: \kdiff{$X_j=x^j_{s_j}+M\Psi(\Lambda,\tau_j)\,a_j$}\;
      Derivative, \kdiff{closed form: $\partial_tX_j=\bar M e^{\Lambda\tau_j}a_j$}\;
      Teacher: \kdiff{$\hat b_j=\bar M\,\bar\Phi(\sg\{X_j\},t_j)$}\;
      Residual: $R_j=\partial_tX_j-\sg\{\hat b_j\}\kdiff{{}=\bar M\eta_j}$\;
      $\Lc_{\text{off}}=\frac{1}{B_o}\sum_j\mathcal{N}\bigl(\|R_j\|^2\bigr)$\;
      Update with $\nabla(\lambda_{\text{diag}}\Lc_{\text{diag}}+\Lc_{\text{off}})$; update EMA\;
    }
    \KwOut{\kdiff{$X^{\operatorname{KFM}}_{s,t}(x)=x+\bar M\bar\Psi(t-s)\bar\Phi(x,s)$}.}
  \end{algorithm2e}
  \end{minipage}
  \caption{\textbf{LSD and \kLSD{} training loops.} Steps that differ are in \kdiff{orange}. }
  \label{fig:lsd-vs-klsd}
\end{figure}

\begin{figure}[ht]
  \centering
  \scriptsize
  \begin{minipage}[t]{0.49\linewidth}
  \begin{algorithm2e}[H]
    \caption{iMF \citep{ZG-YL-ZW-ES-JK-KH:26}}
    \label{alg:imf}
    \KwIn{data $q_1$; model $v^\theta_{s,t}$, EMA copy $\bar v_{s,t}$;  time law $\rho$; normalization $\mathcal{N}$; $\alpha_t,\beta_t$; $B$; $f$; $\lambda_{\text{diag}}$.}
    \Repeat{converged}{
      Sample $B_d=\lfloor fB\rfloor$ pairs $(x_0^i,x_1^i)$ and times $t_i\sim\rho$\;
      $x^i_{t_i}=\alpha_{t_i}x_0^i+\beta_{t_i}x_1^i$, $u^i_{t_i}=\dot\alpha_{t_i}x_0^i+\dot\beta_{t_i}x_1^i$\;
      $\Lc_{\text{diag}}=\frac{1}{B_d}\sum_i\mathcal{N}\bigl(\|v^\theta_{t_i,t_i}(x^i_{t_i})-u^i_{t_i}\|^2\bigr)$\;
      Sample $B_o\!=\!B\!-\!B_d$ pairs $(x_0^j,x_1^j)$ and $(s_j,t_j)\sim\rho_{\text{od}}$\;
      $x^j_{s_j}=\alpha_{s_j}x_0^j+\beta_{s_j}x_1^j$, $u^j_{s_j}=\dot\alpha_{s_j}x_0^j+\dot\beta_{s_j}x_1^j$, $\tau_j=t_j-s_j$\;
      Diagonal velocity: $v_j=v^\theta_{s_j,s_j}(x^j_{s_j})$\;
      JVP of $v^\theta_{s_j,t_j}$ in direction $(v_j,1)$\;
      \quad derivative: $g_j=\partial_sv^\theta_{s_j,t_j}+\nabla_xv^\theta_{s_j,t_j}\cdot v_j$\;
      \quad primal: $w_j=v^\theta_{s_j,t_j}(x^j_{s_j})$\;
      Target: $T_j=\tau_j\,g_j$\;
      Residual: $R_j=w_j-u^j_{s_j}-\sg\{T_j\}$\;
      $\Lc_{\text{off}}=\frac{1}{B_o}\sum_j\mathcal{N}\bigl(\|R_j\|^2\bigr)$\;
      Update with $\nabla(\lambda_{\text{diag}}\Lc_{\text{diag}}+\Lc_{\text{off}})$; update EMA\;
    }
    \KwOut{$X_{s,t}(x)=x+(t-s)\,\bar v_{s,t}(x)$.}
  \end{algorithm2e}
  \end{minipage}\hfill
  \begin{minipage}[t]{0.49\linewidth}
  \begin{algorithm2e}[H]
    \caption{\kiMF{} (ours)}
    \label{alg:kimf}
    \KwIn{data $q_1$; \kdiff{triple $(M,\Lambda,\Phi)$, EMA copy $(\bar M,\bar\Lambda,\bar\Phi)$}; time law $\rho$; normalization $\mathcal{N}$; $\alpha_t,\beta_t$; $B$; $f$; $\lambda_{\text{diag}}$.}
    \Repeat{converged}{
      Sample $B_d=\lfloor fB\rfloor$ pairs $(x_0^i,x_1^i)$ and times $t_i\sim\rho$\;
      $x^i_{t_i}=\alpha_{t_i}x_0^i+\beta_{t_i}x_1^i$, $u^i_{t_i}=\dot\alpha_{t_i}x_0^i+\dot\beta_{t_i}x_1^i$\;
      $\Lc_{\text{diag}}=\frac{1}{B_d}\sum_i\mathcal{N}\bigl(\|\kdiff{M\Phi(x^i_{t_i},t_i)}-u^i_{t_i}\|^2\bigr)$\;
      Sample $B_o\!=\!B\!-\!B_d$ pairs $(x_0^j,x_1^j)$ and $(s_j,t_j)\sim\rho_{\text{od}}$\;
      $x^j_{s_j}=\alpha_{s_j}x_0^j+\beta_{s_j}x_1^j$, $u^j_{s_j}=\dot\alpha_{s_j}x_0^j+\dot\beta_{s_j}x_1^j$, $\tau_j=t_j-s_j$\;
      Diagonal velocity: \kdiff{$v_j=Ma_j$, $a_j=\Phi(x^j_{s_j},s_j)$}\;
      JVP of \kdiff{$\Phi$} in direction $(v_j,1)$\;
      \quad \kdiff{metric: $r_j=\partial_s\Phi+\nabla_x\Phi\cdot v_j-\Lambda a_j$}\;
      \quad \kdiff{closed form: $w_j=M\Psi(\Lambda,\tau_j)a_j/\tau_j$}\;
      Target: \kdiff{$T_j=w_j-v_j+M\Psi(\Lambda,\tau_j)\,r_j$}\;
      Residual: $R_j=w_j-u^j_{s_j}-\sg\{T_j\}$\;
      $\Lc_{\text{off}}=\frac{1}{B_o}\sum_j\mathcal{N}\bigl(\|R_j\|^2\bigr)$\;
      Update with $\nabla(\lambda_{\text{diag}}\Lc_{\text{diag}}+\Lc_{\text{off}})$; update EMA\;
    }
    \KwOut{\kdiff{$X^{\operatorname{KFM}}_{s,t}(x)=x+\bar M\bar\Psi(t-s)\bar\Phi(x,s)$}.}
  \end{algorithm2e}
  \end{minipage}
  \caption{\textbf{iMF and \kiMF{}, one training step each.} Steps that differ are in \kdiff{orange}. }
  \label{fig:imf-vs-kimf}
\end{figure}

\paragraph{Stop-gradients in KFM implementations.}
We have to add additional stop gradients in the \kLSD{} implementation to stabilize the learning. By Proposition~\ref{prop:residuals}, the residual is $R^{L}_{s,t}=M\,\eta(s,t;x)$. A trivial way to lower the loss is to set $M = 0$ which does not make the triple self-consistent. That is why in Algorithm \ref{alg:klsd} we use the EMA copy $\bar M$ when computing the off-diagonal residual. Overall, the matrix $M$ is only trained via the on-diagonal CFM term. On the other hand, \kiMF~described in Algorithm \ref{alg:kimf} does not require any additional modifications apart from the KFM parametrization. 

\paragraph{CIFAR-10 details.} We train class-conditional models on the $50$k training images in pixel space ($3\times 32\times 32$). All arms use DiT-S/2 \citep{WP-SX:23} (width $384$, depth $12$, $6$ heads, patch size $2$, $256$ tokens) with RMS-normalized queries and keys. The unstructured arms condition on $s$ and on a dedicated embedding of the gap $t-s$, and output $v^\theta_{s,t}$ ($32.97$M parameters). The KFM arms use the same DiT conditioned on $s$ only ($32.73$M parameters). Per token, $\Phi(x,s)$ is the final hidden state with a constant channel appended, so $m=385$, and $M$ is the linear DiT output layer. The spectrum $\Lambda$ is a learned constant with one real eigenvalue, fixed at $0$ for the constant channel, and $192$ complex-conjugate pairs. Real parts are bounded as $\operatorname{Re}\lambda=5\tanh(\cdot)\in(-5,5)$, so growing modes are allowed, and $\Lambda$ is initialized near $0$. We train from random initialization for $400$k steps with batch size $256$, AdamW ($\beta=(0.9,0.999)$, no weight decay), learning rate $10^{-4}$ with a $1$k-step linear warmup and no decay, gradient clipping at norm $1.0$, bf16 precision, and EMA decay $0.9999$. We use $f_{\text{diag}}=0.5$ for every arm except LSD, which uses $0.75$, and $\lambda_{\text{diag}}=5$ for LSD, \kLSD{}, and $1$ for iMF and \kiMF{}. Classifier-free guidance is trained into the map \citep{ZG-YL-ZW-ES-JK-KH:26}. The guidance scale $\omega$ is an input of the network, drawn with density $\propto\omega^{-1}$ on $[1,4]$, and labels are dropped with probability $0.1$. The conditional velocity $u$ in Algorithms~\ref{alg:klsd}--\ref{alg:kimf} is replaced by the guided target $v_g=u+(1-1/\omega)\bigl(\sg\{v^{c}_{s,s}\}-v^{\varnothing}_{s,s}\bigr)$, built from the network's own conditional diagonal velocity and one extra no-gradient unconditional pass, and the off-diagonal examples add the auxiliary loss $\mathcal{N}(\|v_{s,s}-v_g\|^2)$ apart from the on diagonal CFM loss. Each sampling step is therefore a single forward pass, and we sample at $\omega=1.5$, which gave the best FID-10k at every NFE in a sweep over $\omega$ for iMF, \kiMF{} and \kLSD{}. Table~\ref{tab:scratch} scores with FID-50k (2048-d Inception features) against the statistics of the $50$k training images, sampling with $K$ uniform steps $t_k=k/K$ from the same $50$k noise samples and labels (seed $12$) for every arm.

\paragraph{CelebA-HQ.} We train unconditional models on CelebA-HQ $256{\times}256$ in the latent space of the Stable Diffusion VAE \citep{RR-AB-DL-PE-BO:22} (\texttt{sd-vae-ft-mse}, scale $0.18215$), whose $4{\times}32{\times}32$ latents give $256$ tokens at patch size $2$. Latents are pre-encoded for each image and its horizontal mirror. Each time an image is drawn, one of the two is chosen with probability $0.5$, and a latent is sampled from the VAE posterior $\mathcal{N}(\mu,\sigma^2)$ rather than taking its mean. The setup is that of CIFAR-10 with the following changes. The backbone is DiT-B/2 (width $768$, depth $12$, $12$ heads), with $130.32$M parameters for the unstructured arms and $129.55$M for the KFM arms, which have $m=769$ modes per token ($1$ real eigenvalue for the constant mode and $384$ complex-conjugate pairs). We train for $800$k steps with batch size $128$ and EMA decay $0.999$, and use uniform time sampling and $f_{\text{diag}}=0.5$ for every arm, with $\lambda_{\text{diag}}=5$ for LSD and \kLSD{}, and $1$ for iMF and \kiMF{}. There is no class label and no guidance, so the target is the plain conditional velocity $u$ and there is no auxiliary loss.

\begin{table}[ht]
  \centering
  \footnotesize
  \renewcommand{\arraystretch}{0.95}
  \begin{tabular}{@{}lll@{}}
    \toprule
    & CIFAR-10 $32{\times}32$ (class-cond.) & CelebA-HQ $256{\times}256$ (uncond.) \\
    \midrule
    Input space & pixels, $3{\times}32{\times}32$ & SD-VAE latents, $4{\times}32{\times}32$ \\
    Backbone & DiT-S/2: width $384$, depth $12$, $6$ heads & DiT-B/2: width $768$, depth $12$, $12$ heads \\
    Tokens & $256$ & $256$ \\
    Trainable parameters & unstructured $32.97$M, KFM $32.73$M & unstructured $130.32$M, KFM $129.55$M \\
    KFM modes $m$ per token & $385$ ($1$ real $+$ $192$ complex pairs) & $769$ ($1$ real $+$ $384$ complex pairs) \\
    $\operatorname{Re}\lambda$ bound / init. & $(-5,5)$ / near $0$ & $(-5,5)$ / near $0$ \\
    \midrule
    Optimizer & AdamW, $\beta=(0.9,0.999)$, wd $0$ & AdamW, $\beta=(0.9,0.999)$, wd $0$ \\
    Learning rate & $10^{-4}$, $1$k linear warmup, constant & $10^{-4}$, $1$k linear warmup, constant \\
    Batch size & $256$ & $128$ \\
    Gradient clipping (norm) & $1.0$ & $1.0$ \\
    EMA decay & $0.9999$ & $0.999$ \\
    Precision & bf16 & bf16 \\
    Training steps & $400$k & $800$k \\
    \midrule
    Time sampling & LSD: logit-normal, $(\mu,\sigma)=(-0.4,1.0)$ & all: uniform, $s\sim\mathcal{U}[0,1]$, $t\sim\mathcal{U}[s,1]$ \\
    & all others: uniform, $s\sim\mathcal{U}[0,1]$, $t\sim\mathcal{U}[s,1]$ & \\
    Loss normalization & $\ell/(\sg(\ell)+10^{-3})^{0.75}$ & $\ell/(\sg(\ell)+10^{-3})^{0.75}$ \\
    $f_{\text{diag}}$ & LSD $0.75$, all others $0.5$ & $0.5$ \\
    $\lambda_{\text{diag}}$ & LSD / \kLSD{} $5$, iMF / \kiMF{} $1$ & LSD / \kLSD{} $5$, iMF / \kiMF{} $1$ \\
    Guidance & $\omega\in[1,4]$, $p(\omega)\propto\omega^{-1}$, label drop $0.1$ & none \\
    \bottomrule
  \end{tabular}
  \caption{{Training hyperparameters for Table \ref{tab:scratch} models.}}
  \label{tab:hparams}
\end{table}

\begin{figure}[t]
  \centering
  \includegraphics[width=\linewidth]{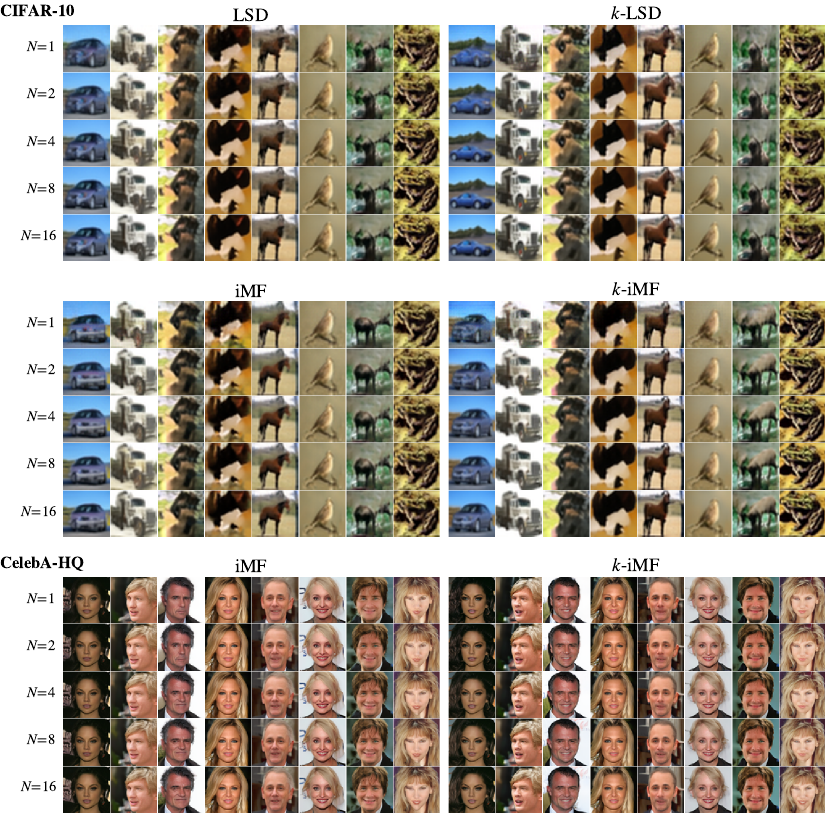}
  \caption{\textbf{Progressive refinement.} Samples as a function of the number of
    sampling steps $N$, using the same eight noise draws for every model.  Within each
    block the unstructured flow map is on the left and its KFM counterpart on the right.
    (Top) CIFAR-10, LSD vs.\ \kLSD{}; (Middle) CIFAR-10, iMF vs.\ \kiMF{};
    (Bottom) CelebA-HQ, iMF vs.\ \kiMF{}.}
  \label{fig:samples}
\end{figure}

\noindent The samples are shown in Figure \ref{fig:samples}. We also perform additional experiments on CIFAR-10 to understand the effect of the $f_{\text{diag}}$ and $\lambda_{\text{diag}}$ parameters on the algorithms. The results are summarized in Table \ref{tab:diag-frac}. The best parameters for each model were used for Table \ref{tab:scratch}.

\begin{table}[ht]
  \centering
  \footnotesize
  \setlength{\tabcolsep}{4pt}
  \renewcommand{\arraystretch}{0.95}
  \begin{tabular}{@{}l r c c l rrrrrr@{}}
    \toprule
    & & & & & \multicolumn{6}{c}{NFE} \\
    \cmidrule(l){6-11}
    Loss & Params & \texttt{diag\_frac} & $\lambda_{\text{diag}}$ & Time sampling & 1 & 2 & 4 & 8 & 16 & 64 \\
    \midrule
    LSD    & 33.0M 
    & $0.75$ & $1$ & logit-normal & 14.50 & 13.69 & 12.38 & 11.58 & 13.70 & 12.07 \\ & 
    & $0.75^\dagger$ & $5$ & logit-normal & 17.50 & \textbf{9.58} & \textbf{7.25} & \textbf{7.20} & \textbf{7.09} & \textbf{5.87} \\ & 
    & $0.5$  & $1$ & logit-normal & \textbf{14.48} & 11.47 & 11.89 & 12.41 & 10.08 & 9.76 \\ & 
    & $0.5$ & $5$ & uniform & 59.04 & 21.28 & 14.60 & 13.87 & 13.69 & 12.73 \\
    \midrule
    \kLSD{} & 32.7M 
    & $0.75$ & $1$ & logit-normal & 22.49 & 22.99 & 22.06 & 22.33 & 21.98 & 19.82 \\ & 
    & $0.75$ & $5$ & logit-normal & 11.29 & 8.13 & 8.05 & 8.14 & 7.32 & 5.40 \\ & 
    & $0.5$  & $5$ & logit-normal & 10.60 & \textbf{7.50} & \textbf{7.47} & 7.55 & 6.85 & \textbf{5.21} \\ & 
    & $0.5^\dagger$ & $5$ & uniform & \textbf{8.99} & 7.73 & 7.97 & \textbf{7.06} & \textbf{6.21} & 5.82 \\
    \midrule
    iMF    & 33.0M 
    & $0.75$ & $1$ & logit-normal & 11.79 & 8.14 & 8.35 & 8.35 & 8.21 & 7.24 \\ &     
    & $0.5$  & $1$ & logit-normal & 11.94 & 8.08 & 7.61 & 7.64 & 7.77 & 7.31 \\ & 
    & $0.5^\dagger$ & $1$ & uniform & \textbf{8.36} & \textbf{5.36} & \textbf{4.87} & \textbf{4.75} & \textbf{4.72} & \textbf{4.67} \\
    \midrule
    \kiMF{} & 32.7M 
    & $0.75$ & $1$ & logit-normal & 10.74 & 5.86 & 6.20 & 6.28 & 5.88 & 4.88 \\ & 
    & $0.5$  & $1$ & logit-normal & 10.10 & 5.54 & 5.70 & 5.76 & 5.47 & 4.61 \\ & 
    & $0.5^\dagger$ & $1$ & uniform & \textbf{8.73} & \textbf{4.96} & \textbf{4.77} & \textbf{4.40} & \textbf{4.19} & \textbf{3.99} \\
    \bottomrule
  \end{tabular}
  \caption{{Ablation results} on class-conditional CIFAR-10. FID ($\downarrow$, 50k samples, uniform schedule, $\omega=1.5$). Rows marked $^\dagger$ are those of Table~\ref{tab:scratch}. Bold marks the best value in each column within each loss.}
  \label{tab:diag-frac}
\end{table}

\newpage
\section{Interpreting the Koopman modes of a trained KFM}
\label{app:modes-details}
Koopman mode analysis \citep{IM:05,CWR-IM-SB-PS-DSH:09} expands a flow
observable, such as the velocity field, in Koopman eigenfunctions, and
calls the vector coefficients of this expansion Koopman modes. Each
mode is a spatial structure, and its eigenvalue sets the frequency and
the growth or decay rate with which it evolves. In practice, the modes
and eigenvalues are estimated from snapshots of a simulation or an
experiment by dynamic mode decomposition (DMD)
\citep{PJS:10,JHT-CWR-DML-SLB-JNK:13,JNK-SLB-BWB-JLP:16}. Reviews of
this approach and of related modal decompositions are given in
\citet{IM:13,KT-SLB-STMD-CWR-TC-BJM-OTS-SG-VT-LSU:17,PJS:22}. Three
ideas from this literature are used to interpret a flow. First, the
eigenvalues separate structures by time scale. In a jet in crossflow,
the Koopman modes separate the high-frequency shear-layer vortices
from the low-frequency shedding of the wall vortices, and they do so
more cleanly than proper orthogonal decomposition
\citep{CWR-IM-SB-PS-DSH:09}. In video, DMD modes with frequencies near
zero form the slowly varying background, and the remaining modes form
the moving foreground \citep{JG-JNK:14}. Multiresolution DMD applies
this split recursively and obtains a hierarchy of slow and fast
components \citep{JNK-XF-SLB:16}. Second, only a subset of the modes
is needed to describe the data. Sparsity-promoting DMD selects this
subset by balancing the number of modes against the error in
reconstructing the snapshots \citep{MRJ-PJS-JWN:14}. Third, the
spatial shape of a mode locates the structure that it describes, for
example the shear-layer vortices along the jet and the wall vortices
behind it \citep{CWR-IM-SB-PS-DSH:09}.

We apply this analysis to the one-step \kiMF{} model on CelebA-HQ whose FID is reported in Table~\ref{tab:scratch}. The backbone DiT splits each image latent into a grid of tokens, and the learned $\Phi$ has $769$ eigenfunctions per token; we exclude the constant mode ($\lambda = 0$) and analyze the remaining $768$, with eigenfunctions $\phi_k$ and eigenvalues $\lambda_k$. Let $m_k$ denote the $k$-th column of $M$. The diagonal velocity $v^{\operatorname{KFM}}_{s,s}(x)=M\Phi(x,s)=\sum_k m_k\,\phi_k(x,s)$, which approximates the marginal velocity $u_s$, is itself a Koopman mode decomposition with modes $m_k$, eigenvalues $\lambda_k$ and eigenfunctions $\phi_k$. Along a trajectory, the $k$-th term evolves as $e^{\lambda_k\tau}$, and integrating from $s=0$ to $t=1$ gives
\begin{equation*}
  X^{\operatorname{KFM}}_{0,1}(x_0)=x_0+\sum_k c_k(x_0),\qquad c_k(x_0):=\psi(\lambda_k,1)\,m_k\,\phi_k(x_0,0).
\end{equation*}
Hence, each generated sample is a sum of mode contributions $c_k$, and each contribution can be measured or removed separately.

\begin{figure}[ht]
  \centering
  \includegraphics[width=0.48\linewidth]{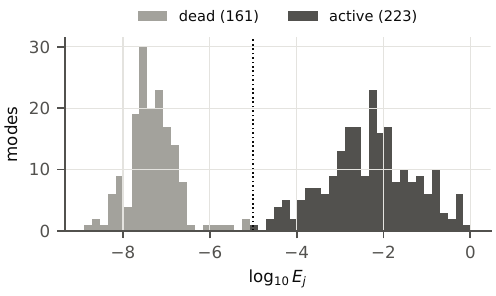}\hfill
  \includegraphics[width=0.48\linewidth]{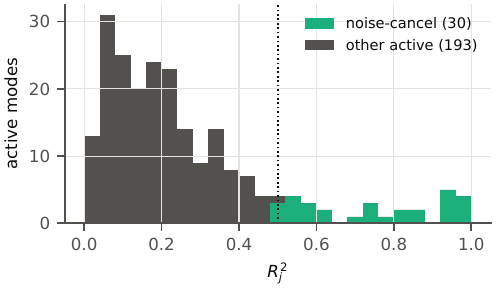}
  \caption{Histograms of mode statistics. Left: $\log_{10}E_k$ over all modes, with the dead-mode threshold $10^{-5}$ (dotted). Right: $R^2_k$ over the modes that are not dead, with the threshold $0.5$ (dotted). Counts are of conjugate pairs; each pair is two modes.}
  \label{fig:modes-hist}
\end{figure}

\begin{figure}[ht]
  \centering
  \includegraphics[width=0.85\linewidth]{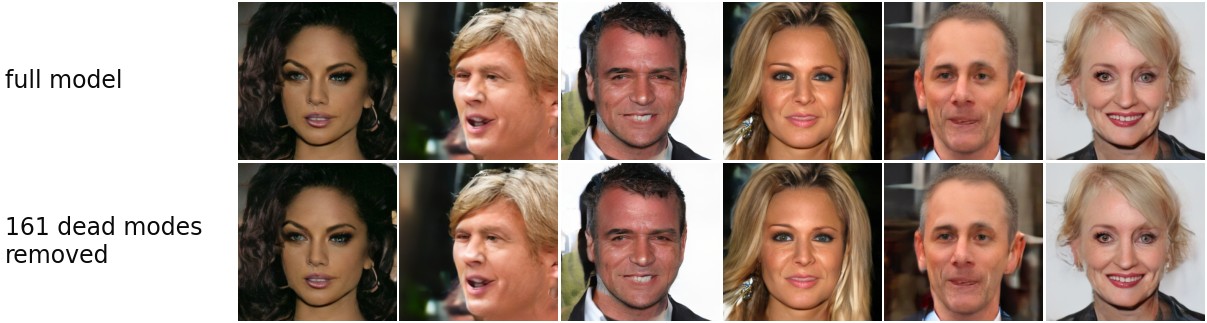}
  \caption{Samples of the full model (top) and with the 322 dead modes removed (bottom).}
  \label{fig:modes-dead}
\end{figure}

We find that the $768$ modes fall into four classes, which we call {dead}, {noise-canceling}, {structure} and {detail}. To define them, let $P=256$ be the number of tokens. For a token $p\in\{1,\dots,P\}$, let $x_0^p\in\R^{16}$ denote the noise at that token, and let $\phi_k^p(x_0)$ and $c_k^p(x_0)$ denote the values of $\phi_k(x_0,0)$ and $c_k(x_0)$ at that token. We draw $N=1000$ noise samples $x_0^{(1)},\dots,x_0^{(N)}$ and define the energy of mode $k$ as the mean squared norm of its contribution at $t=1$,
\begin{equation}
  E_k:=\frac{1}{NP}\sum_{n=1}^{N}\sum_{p=1}^{P}\bigl\|c_k^p\bigl(x_0^{(n)}\bigr)\bigr\|_2^2 .
  \label{eq:mode-energy-main}
\end{equation}
Since $\Lc_{\text{ext}}$ maps real observables to real observables, complex modes come in conjugate pairs $(k,\bar k)$ with $c_{\bar k}=\overline{c_k}$. Only the sum $c_k+c_{\bar k}$ is real. Hence, for such a pair we replace $c_k$ in \eqref{eq:mode-energy-main} by $c_k+c_{\bar k}$, and both modes of the pair receive this energy and the same class. The energies separate into two groups (Figure~\ref{fig:modes-hist}). We call mode $k$ dead if $E_k<10^{-5}$. This gives $322$ dead modes. The median of $\log_{10}E_k$ is $-7.35$ for the dead modes and $-2.28$ for the rest, so the dead modes have energies about five orders of magnitude below the rest. Removing the dead modes, together with their eigenfunctions, changes the generated latents by $0.17\%$, with no visible change in the samples (Figure~\ref{fig:modes-dead}).

Next, for each remaining mode we measure how much of the variation of its eigenfunction is explained by a linear function of the noise at the same token. We fit an affine map from the initial noise $x_0^p$ at token $p$ to the eigenfunction $\phi_k^p$ at token $p$ by least squares:
\begin{equation}
  (\mu_k,B_k):=\operatorname*{arg\,min}_{\mu\in\C,\;B\in\C^{1\times16}}\;\sum_{n=1}^{N}\sum_{p=1}^{P}\bigl|\phi_k^p\bigl(x_0^{(n)}\bigr)-\mu-B\,x_0^{(n),p}\bigr|^2,
  \label{eq:noise-fit}
\end{equation}
where $x_0^{(n),p}$ is the noise of sample $n$ at token $p$. The fraction of $\phi_k$ variance explained by this is
\begin{equation}
  R_k^2:=1-\frac{\sum_{n,p}\bigl|\phi_k^p\bigl(x_0^{(n)}\bigr)-\mu_k-B_k\,x_0^{(n),p}\bigr|^2}{\sum_{n,p}\bigl|\phi_k^p\bigl(x_0^{(n)}\bigr)-\langle\phi_k\rangle\bigr|^2},
  \label{eq:noise-r2}
\end{equation}
where $\langle\phi_k\rangle$ is the mean of $\phi_k^p(x_0^{(n)})$ over $n$ and $p$. Since $\phi_{\bar k}=\overline{\phi_k}$, both modes of a conjugate pair have the same $R_k^2$. For $60$ modes, $R_k^2>1/2$. These modes depend mainly on the input Gaussian noise at their own token, and they carry $62\%$ of the total energy $\sum_kE_k$. Setting them to zero leaves the noise in the sample, while replacing each $\phi_k^p$ by its fit $\mu_k+B_k\,x_0^p$ restores the clean sample (Figure~\ref{fig:modes-ablation}, (ii) and (iii)). Hence, these modes cancel the input noise, and we call them noise-canceling.

\begin{figure}[ht]
  \centering
  \includegraphics[width=0.8\linewidth]{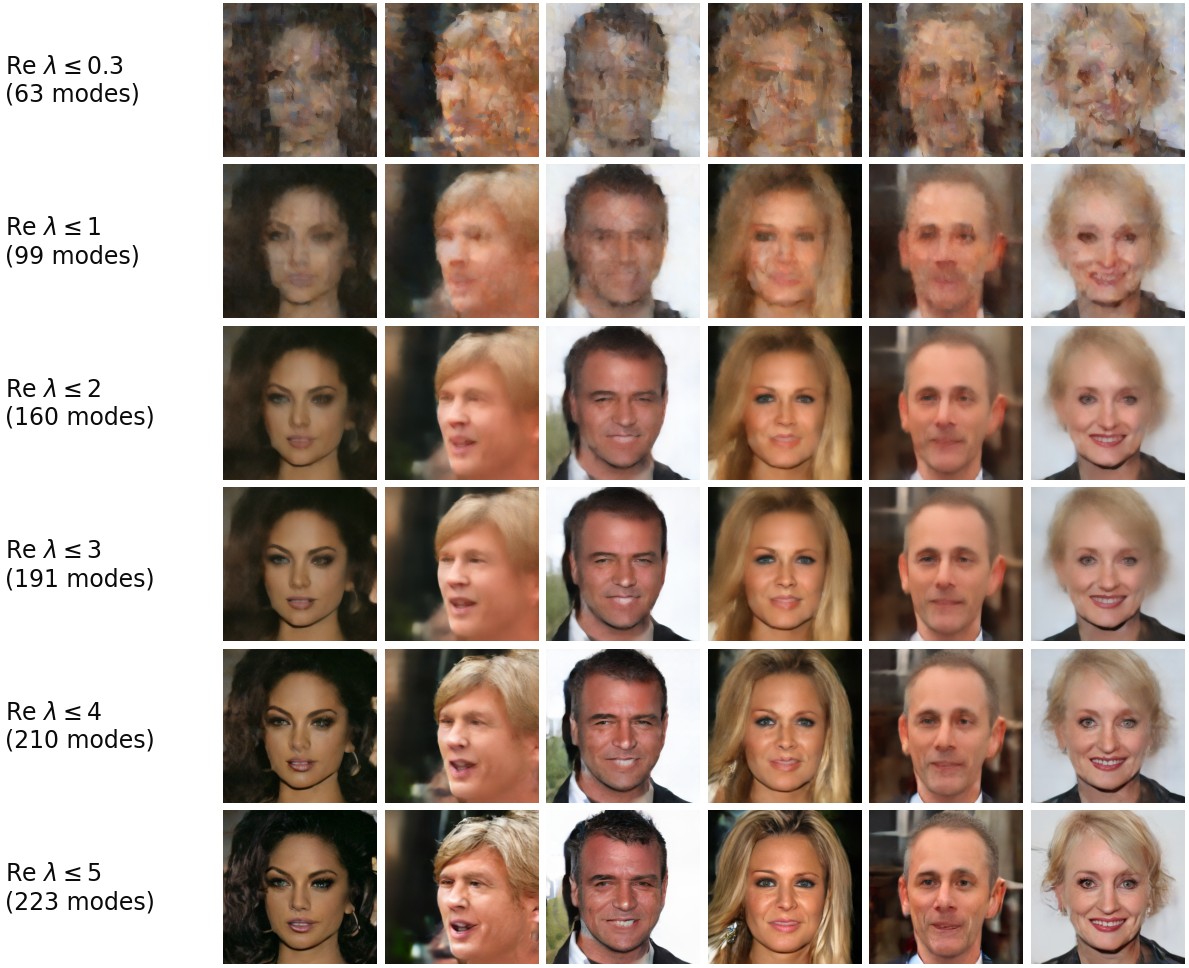}
  \caption{Samples using only the modes that are not dead with $\text{Re}\,\lambda_k$ up to a cutoff. Each column uses the same noise sample.}
  \label{fig:modes-ladder}
\end{figure}

\begin{figure}[ht]
  \centering
  \includegraphics[width=0.85\linewidth]{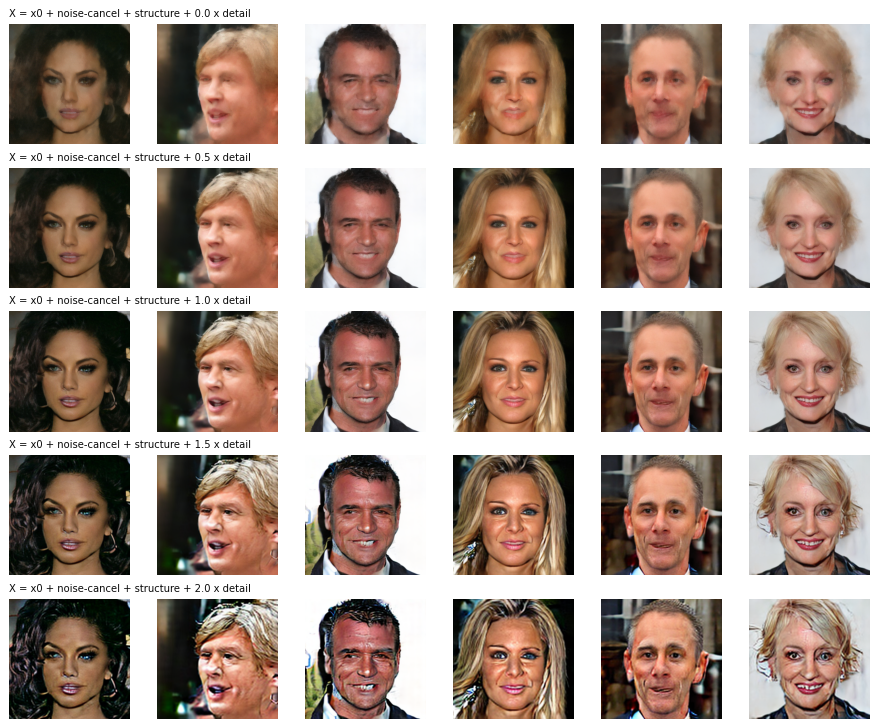}
  \caption{Scaling of the detail modes in one-step \kiMF{} on CelebA-HQ. Each row shows $x_0$ plus the contributions of the noise-canceling and structure modes plus $\alpha$ times the contributions of the detail modes, with $\alpha=0,0.5,1,1.5,2$ from top to bottom. The dead modes are omitted. Each column uses the same noise sample.}
  \label{fig:modes-detail-scale}
\end{figure}

Finally, the magnitude of the $k$-th mode grows as
$e^{\text{Re}\,\lambda_k\tau}$ along a trajectory, so
$\text{Re}\,\lambda_k$ sets how fast the mode acts on the way from
noise to data. Keeping only the modes that are not dead and have
$\text{Re}\,\lambda_k$ below a cutoff builds the sample from coarse to
fine (Figure~\ref{fig:modes-ladder}). We split the remaining $386$
modes at $\text{Re}\,\lambda_k=2$. The $266$ slow modes
($\text{Re}\,\lambda_k\le2$) produce a smooth face with its identity,
pose and lighting. We call them structure modes. The $120$ fast modes
($\text{Re}\,\lambda_k>2$) add hair, skin texture and sharp eyes. We
call them detail modes. Removing the detail modes leaves a smooth
version of the same face (Figure~\ref{fig:modes-ablation}, (iv)). To
isolate their effect further, we scale the sum of the detail-mode
contributions $c_k$ by a factor $\alpha\in\{0,0.5,1,1.5,2\}$ and keep
the noise-canceling and structure modes unchanged
(Figure~\ref{fig:modes-detail-scale}). The value $\alpha=0$ gives the
smooth face and $\alpha=1$ recovers the model sample. For $\alpha>1$,
hair, skin texture and contrast are exaggerated, and at $\alpha=2$ the
samples show visible artifacts. Figure~\ref{fig:modes-maps} shows the
spatial distribution of the energy of each class on the token
grid. Table~\ref{tab:modes} summarizes the four classes.

\begin{table}[ht]
  \centering
  \caption{Classes of Koopman modes in one-step \kiMF{} on CelebA-HQ.}
  \label{tab:modes}
  \begin{tabular}{lrrl}
    \toprule
    class & modes & share of $\sum_kE_k$ & rule\\
    \midrule
    dead & 322 & 0.0\% & $E_k<10^{-5}$\\
    noise-canceling & 60 & 61.8\% & not dead, $R^2_k>0.5$\\
    structure & 266 & 23.8\% & remaining, $\text{Re}\,\lambda_k\le2$\\
    detail & 120 & 14.4\% & remaining, $\text{Re}\,\lambda_k>2$\\
    \bottomrule
  \end{tabular}
\end{table}

\end{document}